\PassOptionsToPackage{rgb,dvipsnames}{xcolor}
\documentclass[11 pt]{article}
\usepackage{graphicx} 
\usepackage{subcaption}
\usepackage{url}
\usepackage{tikz-cd}
\usepackage{tikz}
\usepackage{xcolor}
\usepackage{authblk}
\usetikzlibrary{decorations.pathmorphing, calc}
\usepackage{amsmath}
\usepackage{amsthm}
\usepackage{amssymb}
\usepackage[rgb,dvipsnames]{xcolor}
\usepackage{titling}
\usepackage{diffcoeff,amssymb}
\usepackage{comment}
\usepackage{algorithm}
\usepackage{algpseudocode}
\usepackage{pifont}
\usepackage{amssymb}
\usepackage{braket}
\usepackage{mathtools}
\usepackage{bbm}
\usepackage{mathrsfs}
\usepackage{dsfont}
\usepackage{bm}
\usepackage[title]{appendix}
\usepackage{thmtools,thm-restate}
\usepackage[utf8]{inputenc}
\usepackage[T1]{fontenc}
\usepackage[numbers]{natbib}
\usepackage[left=2.4cm,right=2.4cm,top=2.3cm,bottom=2cm]{geometry}

\DeclareMathOperator{\rank}{rank}
\declaretheorem[name=Proposition]{proposition}
\usepackage{hyperref}
\usepackage{cleveref}
\newtheorem{thm}{Theorem}
\newtheorem{lem}{Lemma}
\newtheorem{cor}{Corollary}  
\newtheorem{rem}{Remark}

\def \G {{\bm G}}
\def \V {{\bm V}}
\def \U {{\bm U}}
\def \c {{\bm c}}

\def \J {{\bm J}}
\def \C {{\bm C}}
\def \e {{\bm e}}

\def \M {{\bm M}}

\def \p {{\bm p}}

\def \v {{\bm v}}
\def \w {{\bm w}}
\def \u {{\bm u}}
\def \x {{\bm x}}
\def \y {{\bm y}}
\def \z {{\bm z}}  
\def \h {{\bm h}}
\def \A {{\bm A}}
\def \B {{\bm B}}
\def \r {{\bm r}}

\def \H {{\bm H}}
\def \S {{\bm S}}

\def \B {{\bm B}}

\def \Rn {{\mathbb{R}}}
\def \Pn {{\mathbb{P}}}
\def \En {{\mathbb{E}}}
\def \I {{\bm I}}

\def \cD {{\mathcal{D}}}
\def \cB {{\mathcal{B}}}

\def \cO {{\mathcal{O}}}
\def \cR {{\mathcal{R}}}

\definecolor{blue-violet}{rgb}{0.54, 0.17, 0.89}

\definecolor{darkgreen}{rgb}{0.2,0.8,0.1}

\definecolor{princetonorange}{rgb}{1.0, 0.56, 0.0}

\usepackage[parfill]{parskip}

\renewcommand{\textcolor}[3][]{#3}
\newcommand{\vchange}[1]{{\color{blue}#1}}
\renewcommand{\vchange}[1]{#1}

\newcommand{\RSnew}[1]{{\color{OliveGreen}#1}}
\renewcommand{\RSnew}[1]{#1}

\newcommand{\rev}[1]{\textcolor{Plum}{#1}}
\renewcommand{\rev}[1]{#1}
\title{Multi-Step Data Forging and Sequential Auditing for Machine Unlearning}

\author{
  Yuan Hui\thanks{Department of Mathematics, UC San Diego
  (yuhui@ucsd.edu).}
  \and
  Rishabh Dixit\thanks{Department of Mathematics, UC San Diego
  (ridixit@ucsd.edu).}
  \and
  Rayan Saab\thanks{Department of Mathematics and Hal{\i}c{\i}o{g}lu Data Science Institute, UC San Diego
  (rsaab@ucsd.edu).}
}

\date{\vspace{-2ex}}

\usepackage{etoolbox}
\newcommand{\compactdisplays}{%
  \setlength{\abovedisplayskip}{6pt plus 2pt minus 2pt}%
  \setlength{\belowdisplayskip}{6pt plus 2pt minus 2pt}%
  \setlength{\abovedisplayshortskip}{0pt plus 1pt}%
  \setlength{\belowdisplayshortskip}{3pt plus 1pt minus 1pt}%
}
\apptocmd{\normalsize}{\compactdisplays}{}{%
  \PackageError{manuscript}{Could not set compact display spacing}{}%
}
\AtBeginDocument{%
  \setlength{\parskip}{3pt plus 1pt minus 1pt}%
  \setlength{\jot}{2pt}%
  \compactdisplays
}
\makeatletter
\expandafter\patchcmd\csname\string\proof\endcsname{\topsep6\p@\@plus6\p@\relax}%
  {\topsep3\p@\@plus1\p@\relax}{}{%
  \PackageError{manuscript}{Could not set compact proof spacing}{}%
}
\makeatother

\begin{document}

\maketitle
\begin{abstract}
Machine unlearning seeks to remove the influence of designated training data from a trained model. Because retraining can be costly, a provider may be tempted to keep the original model while presenting false evidence of unlearning. Data forging enables this by replacing the designated data in a reported training trajectory with other samples that give nearly the same model. We study $k$-step forging, where replacement samples generate $k$ stochastic gradient descent updates that depart from the original parameter trajectory, creating the appearance of removing the data point, before returning to it. We bound the volume of the set of data sequences that achieve this return using the Jacobian $\M_k$ of the map from data sequences to the parameter after $k$ updates. Under smoothness assumptions and a uniform lower bound $\gamma_k>0$ on at least $q_k$ singular values of $\M_k$, this set has relative volume at most $C_{k,\gamma_k}\epsilon^{q_k}$ in a compact domain, where $\epsilon$ is the parameter tolerance. For one-step forging, this improves the previously known $\cO(\epsilon^{q_1/2})$ bound to $\cO(\epsilon^{q_1})$. The volume estimate bounds the probability of forging by random sampling and motivates a sequential audit that accumulates evidence when the reported trajectory lies unusually close to the original and raises an alarm when it crosses a threshold. We calibrate the audit so that, under independent sampling from the data distribution, the probability of any alarm over a finite horizon is at most a chosen level. We also give classes of losses satisfying our assumptions.
\end{abstract}

\section{Introduction}
The increasing deployment of machine learning models that are trained on personal, proprietary,
or other sensitive data has created a growing need for mechanisms that can remove the influence
of selected training samples after a model has been trained. This problem is commonly referred
to as \emph{machine unlearning}, and is motivated in part by data-protection regulations such
as the GDPR and the establishment of ``the right to erasure'' ~\cite{gdpr2016,mantelero2013eu}. \RSnew{Much of the literature in this area focuses on how to do so without retraining from scratch~\cite{cao2015towards,ginart2019making,pmlr-v119-guo20c,bourtoule2021machine,sekhari2021remember,neel2021descent,nguyen2022survey,xu2023machineunlearningsurvey}. Here we consider the related problem of \emph{verifying} a claim of unlearning~\cite{thudi2022necessity,zhang2024verification,xue2026reliable}.}




\RSnew{To see the difficulty, suppose that the sample to be removed was used in a step of stochastic gradient descent (SGD). If another sample yields nearly the same gradient at that iterate, a provider could substitute it in the training record with little change to the reported update. This is an instance of \emph{data forging}~\cite{thudi2022necessity,baluta2023unforgeability,suliman2024data}. Replacing several consecutive samples gives the provider considerably more flexibility, since later updates can compensate for earlier ones.}


\RSnew{\emph{If we replace $k$ consecutive training samples by independent draws
from the data distribution, how likely are we to obtain nearly the same
parameter after $k$ updates? Can we use bounds on this probability to
identify matches that suggest forging?}}

\RSnew{
Dixit et al.~\cite{dixit2025measure} address the first question for
$k=1$ by estimating the volume of the \emph{one-step forging set},
consisting of samples whose gradients are within a prescribed tolerance
of a target gradient. We sharpen this estimate and extend the analysis
to $k$ updates. We then propose a hypothesis-testing framework, that uses this probability, for detecting potential forging in machine unlearning. It consists of a sequential \emph{audit} that accumulates evidence against independent sampling whenever the reported trajectory comes unusually close to the original one. }

\subsection{Related work}

Machine unlearning has been studied from algorithmic, statistical, and systems
perspectives~\cite{cao2015towards,ginart2019making,pmlr-v119-guo20c,bourtoule2021machine,sekhari2021remember,neel2021descent}.
A separate line of work studies adversarial behavior in unlearning and the verification of
unlearning claims. Thudi et al.~\cite{thudi2022necessity} introduced forging as a fundamental
difficulty for auditable unlearning. Baluta et al.~\cite{baluta2023unforgeability} derive
conditions for exact checkpoint unforgeability, with particular attention to numerical
precision. Suliman et al.~\cite{suliman2024data,suliman2025reevaluation} analyze the practical
difficulty and detectability of forged training trajectories. Our work provides an analytic
framework for a general forging problem by quantifying the volume and sampling probability of
such sequences through the geometry of the training dynamics.

Dixit et al.~\cite{dixit2025measure} study one-step forging by estimating the volume of the set
of replacement data points whose gradients approximate a fixed target gradient within tolerance
$\epsilon$. Their analysis uses the mixed derivative matrix $D_{\x}\nabla_{\w}f(\w,\x)$, which
describes how the model gradient changes with the data. Its right singular vectors identify
directions in data space along which perturbations have a small or large effect on the
gradient. In particular, directions with singular values bounded below by $\gamma>0$ constrain
the extent of the forging set. Combining local Taylor estimates with a covering argument, they
show that, if at most $r$ input singular values (including zeros) lie below $\gamma$ uniformly
over a compact data domain, the volume of the forging set is bounded by a constant times
$\epsilon^{(d-r)/2}$, where $d$ is the data dimension. Under additional density and tail
assumptions, they obtain corresponding bounds on the probability of forging by random sampling.
In this work, we show that the order of the volume estimate can be improved to $\epsilon^{d-r}$, and we extend the analysis to $k$-step forging, where the perturbations to different samples can
compensate for one another. The relevant directions are now right singular vectors of a matrix
describing how the parameter after $k$ updates depends on the full data sequence, and lie in
the $kd$-dimensional space of such sequences. We use the resulting probability bounds to
construct a sequential audit for forging.

Sequential testing provides a general framework for accumulating evidence as observations
arrive. Ramdas et al.~\cite{ramdas2023game} review sequential inference based on test
martingales and e-processes, which provides error guarantees under continuous monitoring and
optional stopping. Our audit uses a nondecreasing score and the marginal trajectory-matching
probability bounds derived from our analysis to control the Type~I error over a finite horizon,
without requiring the score to be an e-process.

\subsection{Overview and contributions}

The main difficulty in multi-step forging is that changes introduced by different samples can
compensate for one another. A replacement sequence may therefore produce a parameter close to the
reference after $k$ updates without matching any of the intermediate parameters. Consequently,
applying one-step forging bounds separately at each update does not capture all successful
replacement sequences. Moreover, whereas the one-step analysis varies the data at a fixed model
parameter, changing an early sample also changes the parameters at which subsequent gradients are
evaluated.

We address these dependencies by treating the parameter after $k$ updates as a function $F_k(\z)$
of the entire data sequence $\z=(\x_0,\ldots,\x_{k-1})$, with the initial parameter held fixed.
Differentiating the training recursion gives a linear approximation of such a map by $DF_k(\z)=-\M_k(\z)$. Each block of $\M_k$ contains
a mixed derivative transported through products of the Jacobians of subsequent updates. 
Thus, controlling the mixed derivatives at single steps is not sufficient to describe the geometry of the multi-step forging set. Rather, we need quantitative bounds on the singular values of the combined matrix $\M_k$.

The idea is as follows. Let $\z^\ast\in\Rn^{kd}$ be a reference data sequence. Our goal is to estimate the volume of the forging set $S_\epsilon = \{\z\mid \|F_k(\z)-F_k(\z^\ast)\|\le\epsilon\}$.  Suppose that throughout the
data domain at least $q_k$ singular values of $\M_k(\z^\ast)$ are bounded below by $\gamma_k>0$. 
These singular vectors span a  $q_k$-dimensional \RSnew{subspace} in the data space. We denote this subspace and its orthogonal complement with dimension $r_k := kd-q_k$ by $E$ and $E^\perp$ respectively. Then for each \RSnew{$\z$}, there exist $\u\in\Rn^{q_k}$ and $\v\in\Rn^{r_k}$ such that $\z -\z^\ast= E\u + E^\perp\v$.
At $\z^\ast$, we choose \RSnew{a}
neighborhood with radius $\rho$ independently of $\epsilon$ and estimate the volume of the forging set within it. We do this by first \RSnew{bounding} the Lebesgue measure \RSnew{of the slice obtained} when $\v$ is fixed, \RSnew{by order $\epsilon^{q_k}$}. Integrating over the remaining coordinates in the neighborhood gives the local volume bound of  order $\rho^{r_k}\epsilon^{q_k}$. Covering
the compact domain by a number of such neighborhoods with a radius independent of $\epsilon$,
the global bound has the same exponent in~$\epsilon$.  Instead, the argument previously developed in~\cite{dixit2025measure}  uses neighborhoods
of radius proportional to $\sqrt{\epsilon}$, 
which results in a global bound of order $\epsilon^{q_k/2}$. 

\RSnew{With our refined volume bounds in hand,} assumptions on the data density and its tails, allow us to obtain a probability
bound, which  we use to develop a sequential auditing \RSnew{procedure}. Under independent sampling from the
data distribution, close agreement with a fixed reference trajectory can be unlikely. Our audit
accumulates a score when the reported and reference parameters are sufficiently close, and raises
an alarm when the score crosses a threshold. Our bounds control the probability of a close match
at each iteration, but not conditional on the observed history. They therefore do not directly
provide the conditional expectation bounds used to construct test supermartingales as in, say,
\cite{ramdas2023game}. We instead use a nondecreasing score that preserves accumulated evidence
during departures from the reference. Its bounded logarithmic increments allow us to control its
expected logarithm using the marginal bounds. Because the score never decreases, it reaches the
rejection threshold by time $T$ if and only if its value at time $T$ is at least that threshold.
We can therefore control the probability of any false alarm using a bound at this final time.

Our main contributions are as follows. 
\begin{itemize}
    \item \textbf{Volume and probability bounds.}
    \RSnew{We show that} under smoothness assumptions and the uniform singular value bound above, the relative volume
    of the $k$-step forging set in a compact convex data domain is at most
    $C_{k,\gamma_k}\epsilon^{q_k}$ (\Cref{thm:k-global}). For $k=1$, this gives exponent $q_1$ in place of the exponent
    $q_1/2$ obtained by the Taylor expansion and covering argument in \cite{dixit2025measure}.
    Under log-Lipschitz density and tail assumptions, we obtain a corresponding bound on the
    probability of forging by independent sampling in \Cref{thm:prob-k}.

    \item \textbf{Sequential auditing.}
    We construct an audit and give a sufficient condition on its parameters ensuring that the
    probability of any false alarm by a prescribed horizon $T$ is at most a chosen level
    $\delta\in(0,1)$ as shown in \Cref{thm:type1}. Here, a false alarm means rejecting the hypothesis of independent sampling
    from the specified data distribution when that hypothesis holds. 

    \item \textbf{Training dynamics and spectral assumptions.}
    We show that the Lipschitz bound for the Jacobian \RSnew{after $k$ steps} grows at most exponentially with
    the number of updates, and at most quadratically for convex losses with a suitable stepsize (\Cref{lem:kstep-seconvar} and \Cref{rem:alpha}).
    We quantify how these bounds restrict the choice of matching tolerances \RSnew{$\epsilon_k$} in the audit under different spectrum assumptions in \Cref{cor:eps-decay-rate-A3} and \Cref{cor:eps-decay-rate}. We also
    give classes of losses for which a fixed number of singular values of $\M_k$ remain uniformly
    bounded away from zero (\Cref{prop:bilinear-spectrum} and \Cref{prop:kernel-spectrum}).
\end{itemize}

We first formulate the problem, develop the volume estimate, and derive the probability bound. We
then construct and analyze the audit and examine the singular value assumptions.

\section{Problem formulation}\label{sec:formulation}
In this section, we formalize the problem and introduce the notation we use in this work.

\subsection{Multi-step forging}\label{subsec:forging-set}
Let $\mathcal X\subseteq\Rn^d$ be the data space and $\mathcal W\subseteq\Rn^n$ be the
parameter space. Let $f:\mathcal W\times\mathcal X\to\Rn$ be the loss function and write
\[
g(\w,\x):=\nabla_{\w}f(\w,\x).
\]
Fix an initial parameter $\w_0^\ast\in\mathcal W$ and stepsizes
$\eta_0,\ldots,\eta_{k-1}>0$. For a data sequence
$\z=(\x_0,\ldots,\x_{k-1})\in\mathcal X^k$, initialize $\w_0=\w_0^\ast$ and perform
$k$ stochastic gradient descent (SGD) updates,
\begin{equation}\label{eq:sgd}
\w_{t+1}=\w_t-\eta_t\,g(\w_t,\x_t),
\qquad t=0,\ldots,k-1.
\end{equation}
Write $F_k(\z):=\w_k(\z)$ for the terminal parameter obtained from this recursion.
Given a reference sequence $\z^\ast=(\x_0^\ast,\ldots,\x_{k-1}^\ast)\in\mathcal X^k$,
its terminal parameter is $\w_k^\ast=F_k(\z^\ast)$.

For a tolerance $\epsilon\geq 0$, define the $k$-step forging set as
\[
S_{k,\epsilon}(\w_0^\ast,\z^\ast)
:=
\bigl\{\z\in\mathcal X^k:\|F_k(\z)-\w_k^\ast\|\leq\epsilon\bigr\}.
\]
For $k=1$, \RSnew{this reduces} to the one-step forging set defined by the gradient matching $\bigl\|g(\w_0^\ast,\x)-g(\w_0^\ast,\x^\ast)\bigr\|\le\epsilon'$ \rev{with $\epsilon' = \epsilon/\eta$} as in~\cite{dixit2025measure}.
For $k>1$, the intermediate
parameters may differ, since later updates can compensate for a perturbation introduced by
an earlier sample. Our first objective is to estimate the $kd$-dimensional volume of
$S_{k,\epsilon}(\w_0^\ast,\z^\ast)\cap \mathcal{D}_2^k$, where $\mathcal{D}_2\subseteq\mathcal X$ is a
compact data domain.

\subsection{Probability bound and sequential auditing}

Suppose that the data sample at each step is drawn independently from a distribution $P$. We study the probability that an independently sampled data sequence forges the reference terminal parameter after $k$ steps
$\mathbb P_{\z\sim P^{\otimes k}}
\left(
\|\w_k(\z)-\w_k^\ast\|\leq\epsilon
\right)$.
Under regularity assumptions on the density of $P$ and its tails, the volume estimate for $S_{k,\epsilon}$ yields an upper bound on this probability.

\rev{Suppose an auditor has access to all information necessary to reconstruct
the original training trajectory $\{\w_t^\ast\}_{t\geq 0}$,
including the initialization, loss function, and data used at each update.
The auditor is also provided with an alternative trajectory
$\{\w_t\}_{t\geq 0}$, submitted by the model trainer as a claimed
unlearning trajectory. The auditor's goal is to determine whether the submitted trajectory
is actually generated by randomly sampling 
or exhibits evidence of forging.} We consider the hypotheses
\RSnew{\begin{itemize}
    \item[$H_0$:] The samples generating the observed updates are independent
    draws from some distribution $P$ in a class $\mathcal{P}$ (which we specify
    in Section~5.1).
    \item[$H_1$:] The joint law of the samples generating the observed updates
    differs from the product measure $P^{\otimes T}$ for every $P \in \mathcal{P}$, where $T$
    is the audit horizon.
\end{itemize}}

At iteration $t$, 
for a tolerance $\epsilon_t>0$, a small value of $\|\w_t-\w_t^\ast\|$, i.e., the difference between the parameters, indicates that the
observed trajectory closely matches the reference. The multi-step forging
analysis provides an upper bound on how likely such a match should occur
under $H_0$.
At each step, the auditor accumulates evidence of unusually close agreement with the reference. Let $K_t\geq1$ denote the factor contributed at step $t$, \RSnew{and which we will specify later}. We define
\[M_0:=1,\qquad M_t:=\prod_{s=1}^t K_s.\]
For a rejection threshold $A>1$, the auditor rejects $H_0$ once $M_t\geq A$. We analyze the Type I error and give a quantitative condition for choosing the test parameters. Throughout, the reference trajectory, data to be deleted and model initialization are fixed.

\subsection{Notation}\label{NOTE}
Vectors and matrices are denoted by boldface symbols. The symbols $\bm 0$ and $\bm I$ denote the zero matrix and the identity matrix with dimensions determined by context. All vector norms are Euclidean and matrix norms are induced operator norms if without specification. The notation $\|\A\|_F$ denotes the Frobenius norm.
We write $\#E$ for the cardinality of a finite set $E$,
$\mathbf 1_E$ for its indicator, and $\e_i$ for the
$i$th standard basis vector. For symmetric matrices, $\A\preceq\B$ means that
$\B-\A$ is positive semidefinite. For positive sequences $(a_t)$ and $(b_t)$, we write $a_t\asymp b_t$ if there exist constants $0<c\le C<\infty$, independent of $t$, such that $c\,b_t\le a_t\le C\,b_t$ for all $t\ge1$.

We use $\mathcal{D}_1\subset\mathbb R^n$ for the parameter domain and $\mathcal{D}_2\subset\mathbb R^d$ for the data domain. $\cD_i^k$ denotes a Cartesian power. We write $\mathcal B_r(\x)$ for an open Euclidean ball, $\operatorname{diam}(D)$ for a set's diameter, and $\omega_m=\pi^{m/2}/\Gamma(m/2+1)$ for the unit-ball volume, with $\omega_0=1$. The symbol $\oplus$ denotes an orthogonal sum and $A+B$ a Minkowski sum. We also write $\mu_m=\operatorname{vol}_{\mathbb R^m}$
for $m$-dimensional Lebesgue measure, and
$\operatorname{vol}_E$ for the Euclidean volume
on a subspace $E$.

Let $P$ be a probability measure on $\mathbb R^d$. We denote by $P^{\otimes k}$
its $k$-fold product measure, and write
$\mathbb{P}_{\boldsymbol{z}\sim P^{\otimes k}}(E)$
for the probability of an event $E$ when
$\boldsymbol{z}$ is sampled according to
$P^{\otimes k}$. 
 We write $\nabla_{\w}f(\w,\cdot)$ for the gradient vector of a real-valued function
$f$ with respect to $\w$, and $\partial_s f(s,\cdot)$ for the differentiation in a scalar argument $s$.
We use $D_{\x}g(\x,\cdot)$ for the Jacobian matrix
of a vector-valued function $g$ with respect to $\x$. When there is only one variable and
differentiation variable is clear, we omit the subscript, and write as 
$Dg(\x)$. In particular, we denote the Hessian of a real-valued function $f$ with respect
to $\w$ by $\nabla_{\w}^2 f = D_{\w}(\nabla_{\w}f)$.
For $m\in\mathbb{N}$, we denote by $\mathcal{C}^m$ the class of
$m$-times continuously differentiable functions.

\section{Volume estimate of the $k$-step forging set}\label{sec:vol-estimate}
In this section, we present \RSnew{an} analysis of the $k$-step forging set. We begin by presenting the improved results for one-step forging, then extend the analysis for $k\ge1$. 
Let $f(\w,\x):\Rn^n\times\Rn^d\to\Rn$ be the loss function and let $g(\w,\x)\coloneqq \nabla_{\w}f(\w,\x)$. Define $F_k(\z)$ to be map from a data sequence $\z$ to a parameter after $k$ steps of SGD as defined in \eqref{eq:sgd}. We recall the definition of a $k$-step forging set from Section~\ref{subsec:forging-set}.

Throughout this section, we restrict the forging set to data domain $\mathcal{D}_2^k$ and write
\begin{equation}\label{def:forging-set}
S_\epsilon(\w_0,\z^\ast)
:=S_{k,\epsilon}(\w_0,\z^\ast)\cap \mathcal{D}_2^k
=\{\z\in \mathcal{D}_2^k:\|F_k(\z)-\w^\ast\|\le\epsilon\},
\end{equation}
\RSnew{where $\w^\ast=F_k(\z^\ast)$}. Both trajectories start from the same parameter $\w_0=\w_0^\ast$.
We consider a constant stepsize $\eta>0$ and a positive Lipschitz bound $L>0$. We use the following assumptions throughout the analysis.

\textbf{A1.} Assume that $g(\w,\x)$ is continuously differentiable on an open set $U\subseteq \Rn^n\times\Rn^d$ containing $\mathcal{D}_1\times \mathcal{D}_2$, and its Jacobian
\[
\J(\w,\x):=D_{(\w,\x)} g(\w,\x)
=
\begin{bmatrix}
\nabla_\w^2 f(\w,\x) & D_{\x} \nabla_\w f(\w,\x)
\end{bmatrix}
\in \mathbb{R}^{n\times (n+d)}
\]
is $L$-Lipschitz in $(\w,\x)$, i.e. for all $(\w_1,\x_1),(\w_2,\x_2)\in \mathcal{D}_1\times \mathcal{D}_2$,
\begin{equation}\label{eq:J-Lip}
\|\J(\w_1,\x_1)-\J(\w_2,\x_2)\|
\le L \left\|
\begin{bmatrix}
\w_1-\w_2\\
\x_1-\x_2
\end{bmatrix}\right\|.
\end{equation}
\textbf{A2.} Define $\H(\w,\x) := \nabla_\w^2 f(\w,\x)$ and $\M(\w,\x) := D_{\x}\nabla_\w f(\w,\x)$.
Assume that $\mathcal{D}_1,\mathcal{D}_2$ are convex and compact with nonempty interiors. For the fixed initial parameter, assume that every trajectory driven by a sequence in $\mathcal{D}_2^k$ remains in $\mathcal{D}_1$ over the horizon under consideration. Then 
\begin{equation}\label{eq:M/H-bound}
    B_M := \sup_{(\w,\x)\in \mathcal{D}_1\times \mathcal{D}_2}\|\M(\w,\x)\|<\infty,
\qquad
B_H := \sup_{(\w,\x)\in \mathcal{D}_1\times \mathcal{D}_2}\|\H(\w,\x)\|<\infty.
\end{equation}
\rev{If the supremum defining $B_H$ is zero, we take $B_H$ to be
any strictly positive upper bound on the supremum instead.}

\textbf{A3.}
For any integer $k\ge1$, assume there are constants $\gamma_k>0$ and an integer $0\le r_k<kd$ such that the following holds uniformly over trajectories driven by sequences in $\mathcal{D}_2^k$. 
\rev{Define a data sequence with length $k$ as $\z = (\x_0,...,\x_{k-1})$ and the $k$-step second variation matrix as $\M_k(\z) := -DF_k(\z)$. Assume that it has at most $r_k$ singular values strictly smaller than $\gamma_k$. In particular, when $k=1$, $\M_1(\x_0) = \eta \M(\w_0,\x_0)$. Equivalently, if
\[
r_{\gamma_k}(\M_k)
:=
\#\left\{
j\in\{1,\dots,kd\}:
\sigma_j(\M_k)<\gamma_k
\right\},
\]
then $r_{\gamma_k}(\M_k)\le r_k$ uniformly over these trajectories. We write $r_{\gamma_k}$ 
when emphasizing its dependence on the threshold. In particular, $kd-r_k\le\min\{kd,n\}$ where $n$ is the number of rows. }


\subsection{An improved volume estimate for one-step forging}
\label{subsec:one-step-volume}

Consider one-step forging, where the geometry can be seen directly from
the dependence of a single update on the data. The parameter obtained from
a sample $\x$ is $F_1(\x)=\w_0-\eta g(\w_0,\x)$.
For a reference sample $\x^\ast\in \mathcal{D}_2$, and a reference parameter $\w^\ast=F_1(\x^\ast)$, write
\[
S_\epsilon
:=
S_{1,\epsilon}(\w_0,\x^\ast)\cap \mathcal{D}_2
=
\bigl\{\x\in \mathcal{D}_2:\|F_1(\x)-\w^\ast\|\leq\epsilon\bigr\}.
\]
The
one-step second variation matrix is
\[
\M_1(\x):=-DF_1(\x) = \eta D_{\x}g(\w_0,\x).
\]

We first present the volume estimate of the forging set within a $\rho$-neighborhood of $\x^\ast$. 

\begin{proposition}[Local volume estimate for one-step forging]
\label{prop:one-step-local-volume}
Assume \textbf{A1}--\textbf{A3}. Fix $\gamma>0$. Suppose that at least $q\geq1$
singular values of $\M_1(\x^\ast)$ are at least $\gamma$, and write
$r=d-q$. For $\epsilon>0$, and $\eta L\rho\leq\gamma/2$,
\[
\mu_d\!\left(S_\epsilon\cap\mathcal B_\rho(\x^\ast)\right)
\leq
\omega_r\rho^r\,\omega_q
\left(\frac{2\epsilon}{\gamma}\right)^q.
\]
\end{proposition}
\begin{proof}[Proof sketch]
Decompose $\Rn^d$ into the subspace spanned by $q$ orthonormal
right singular vectors of $\M_1(\x^\ast)$ with singular values
at least $\gamma$ and its $r$-dimensional orthogonal complement. 
By \textbf{A1} and the condition $\eta L\rho\leq\gamma/2$, the fundamental theorem of calculus and Taylor expansion
shows that
\begin{equation}\label{eq:r-slice-lower}
\|F_1(\x)-F_1(\x')\|
\geq \frac{\gamma}{2}\|\x-\x'\|
\end{equation}
for any two points $\x$ and $\x'$ in $\mathcal{D}_2\cap\mathcal B_\rho(\x^\ast)$
whose difference lies in the selected $q$-dimensional subspace.
Since the outputs of points in $S_\epsilon$ are within $\epsilon$
of $F_1(\x^\ast)$, each slice of
$S_\epsilon\cap\mathcal B_\rho(\x^\ast)$ along this subspace
has diameter at most $4\epsilon/\gamma$ and hence
$q$-dimensional volume at most
$\omega_q(2\epsilon/\gamma)^q$.
Integrating over the remaining $r$ directions gives the results. \RSnew{The f}ull proof is in Appendix~\ref{app:local-vol-estimate-proof}.
\end{proof}

\RSnew{The same estimate holds with $\mathcal B_\rho(\x^\ast)$ replaced
by $\mathcal B_\rho(\bar{\x})$ for any $\bar{\x}\in \mathcal{D}_2$,
provided at least $q$ singular values of $\M_1(\bar{\x})$
are at least $\gamma$.
The target $F_1(\x^\ast)$ remains fixed, since the proof uses
the target only to bound the distance between the outputs of
two forging points by $2\epsilon$.}

\begin{rem}[Choice of the covering radius]
The condition $\eta L\rho\leq\gamma/2$ ensures that on each slice \rev{of the decomposed $q$-dimensional subspace},
the distance between the outputs is at least $\gamma/2$ times the
distance between the inputs (\eqref{eq:r-slice-lower}). More generally, \rev{for any two points $\x$ and $\x'$ in $\mathcal{D}_2\cap\mathcal B_\rho(\x^\ast)$
whose difference lies in the selected $q$-dimensional subspace, $\|F_1(\x) - F_1(\x')\|
\geq (\gamma-\eta L\rho)\|\x-\x'\|$.}
The bound in
Theorem~\ref{thm:one-step-global-volume} holds with
\[
\left(\frac{\epsilon}{\rho(\gamma-\eta L\rho)}\right)^q
\quad\text{in place of}\quad
\left(\frac{2\epsilon}{\gamma\rho}\right)^q.
\]
Any such radius fixed independently of $\epsilon$ preserves the
global tolerance exponent $q$. \RSnew{For simplicity}, we choose $\rho<\gamma/(2\eta L)$ for analysis.
\end{rem}

We now pass from the local estimate to a bound on the full one-step forging
set $S_\epsilon$ in $\mathcal{D}_2$. 

\begin{thm}[Global volume estimate for one-step forging]
\label{thm:one-step-global-volume}
Assume \textbf{A1}--\textbf{A3}. Let $\gamma=\gamma_1$ and $r=r_1$
be the threshold and the uniform upper bound in \textbf{A3} for $k=1$,
and define $q=d-r$. Let $\mathcal B_\tau(\c)\subseteq \mathcal{D}_2$ for some
$\tau>0$. Then, for $\epsilon>0$, and $\rho>0$
satisfying $\eta L\rho\leq\gamma/2$, the relative volume of the one-step forging set
satisfies
\[
\frac{\mu_d(S_\epsilon)}{\mu_d(\mathcal{D}_2)}
\leq
\min\!\left\{
1,\,
\frac{\omega_r\omega_q}{\omega_d}
\left(2+\frac{\rho}{\tau}\right)^d
\left(\frac{2\epsilon}{\gamma\rho}\right)^q
\right\}.
\]
\end{thm}

\begin{proof}
\rev{As in~\cite[Appendix~D.3]{dixit2025measure},
we pass from local to global volume estimates
using a covering argument.}
Choose a maximal $\rho$-separated set
$\{\x_i\}_{i=1}^N\subseteq S_\epsilon$. By Lemma~\ref{lem:packing},
\[
S_\epsilon\subseteq\bigcup_{i=1}^N\mathcal B_\rho(\x_i),
\qquad
N\leq
\left(\frac{2}{\rho}+\frac{1}{\tau}\right)^d
\frac{\mu_d(\mathcal{D}_2)}{\omega_d}.
\]

For the ball centered at $\x_i$, let
\[
r_i:=r_\gamma\bigl(\M_1(\x_i)\bigr)
=\#\bigl\{j\in\{1,\ldots,d\}:\sigma_j(\M_1(\x_i))<\gamma\bigr\}.
\]
Thus $\M_1(\x_i)$ has exactly $d-r_i$ singular values at least $\gamma$.
Since \textbf{A3} holds uniformly on
$\mathcal{D}_2$, we have $r_i\leq r$ at every center, and hence $d-r_i\geq d-r=q$ for $i=1,\ldots,N$.
The local argument of Proposition~\ref{prop:one-step-local-volume} therefore gives
the same upper bound at every center,
\[
\mu_d\!\left(S_\epsilon\cap\mathcal B_\rho(\x_i)\right)
\leq
\omega_r\rho^r\,\omega_q
\left(\frac{2\epsilon}{\gamma}\right)^q.
\]
Summing over the cover and using $d-r=q$, we obtain
\begin{align*}
\frac{\mu_d(S_\epsilon)}{\mu_d(\mathcal{D}_2)}
&\leq
\frac{\omega_r\omega_q}{\omega_d}
\left(\frac{2}{\rho}+\frac{1}{\tau}\right)^d
\rho^r\left(\frac{2\epsilon}{\gamma}\right)^q=
\frac{\omega_r\omega_q}{\omega_d}
\left(2+\frac{\rho}{\tau}\right)^d
\left(\frac{2\epsilon}{\gamma\rho}\right)^q.
\end{align*}
\end{proof}

The dependence on $\rho$ explains the improvement over the one-step bound
in~\cite{dixit2025measure}. To see this, take
$\rho=\sqrt{\epsilon}$, which satisfies $\eta L\rho\leq\gamma/2$ for
all sufficiently small $\epsilon$. At this radius, the local volume bound
is $\cO(\epsilon^{q+r/2})$, while the packing lemma bounds the number of
balls by $\cO(\epsilon^{-d/2})$. Their product gives
$\cO(\epsilon^{q+r/2-d/2})=\cO(\epsilon^{q/2})$, recovering the previous
exponent $(d-r)/2$. The proof of \Cref{thm:one-step-global-volume} uses a radius independent of $\epsilon$ as long as $\eta L\rho\leq\gamma/2$. The covering
number $N\sim\cO(\rho^{-d})$ is then bounded independently of $\epsilon$, so the global estimate
\RSnew{maintains} the local exponent $q=d-r$.

\subsection{Extension to multi-step forging}

\RSnew{Let us start by developing some} \rev{intuition on how the effects of earlier data
points propagate through successive updates and what structure the $k$-step second-variation matrix $\M_k$ possesses.} Consider two SGD updates starting from a fixed
parameter $\w_0$,
\[
\w_1=F_1(\x_0)=\w_0-\eta g(\w_0,\x_0),
\qquad
\w_2=F_2(\x_0,\x_1)
=\w_1-\eta g(\w_1,\x_1).
\]
Since $DF_1(\x_0)
=-\eta D_{\x}g(\w_0,\x_0)
=-\eta\M(\w_0,\x_0)$,
a change of the first sample $\x_0$ in the direction
$\h_0$ induces a first-order change in $\w_1$ given by
$-\eta\M(\w_0,\x_0)\h_0$. This change affects the second
update in two places. By the chain rule,
\begin{align*}
D_{\x_0}F_2(\x_0,\x_1)
&=DF_1(\x_0)
-\eta\H(\w_1,\x_1)DF_1(\x_0)\\
&=-\eta\A_1\M(\w_0,\x_0),
\qquad
\A_1:=\I-\eta\H(\w_1,\x_1).
\end{align*}
Thus, $\A_1$ describes how the second update propagates
the first-order change induced by the first sample.
The second sample $\x_1$
affects only the gradient evaluated at the second update,
giving
\[
D_{\x_1}F_2(\x_0,\x_1)
=-\eta\M(\w_1,\x_1).
\]

Putting these two contributions together, for
$\z=(\x_0,\x_1)$ and $\h=(\h_0,\h_1)$, the first-order
change in the terminal parameter is
\rev{\begin{align*}
DF_2(\z)\h
&=
\underbrace{-\eta\A_1\M(\w_0,\x_0)\h_0}
_{\text{propagated effect of the first sample}}
-
\underbrace{\eta\M(\w_1,\x_1)\h_1}
_{\text{direct effect of the second sample}}\\
&=\quad-\begin{bmatrix}
    \eta\A_1\M(\w_0,\x_0) & \eta\M(\w_1,\x_1)
\end{bmatrix}\h
\end{align*}}
\rev{So the two-step second variation matrix is $\M_2(\z)=\begin{bmatrix}
    \eta\A_1\M(\w_0,\x_0) & \eta\M(\w_1,\x_1)
\end{bmatrix}$.} From this decomposition, we see that 
the first sample may induce a substantial change in the
intermediate parameter, yet a properly chosen second
sample can offset its propagated effect at the terminal
parameter. 

This motivates studying the singular values and the right
singular vectors of $\M_2(\z)$. Each right singular vector
represents a direction of joint effect of the two
samples, and its corresponding singular value quantifies the strength in the response of the terminal parameter
along that direction. For instance, directions associated with the small
singular values therefore allow the samples to vary with
relatively little first-order change in the terminal
parameter. 

The same reasoning extends to $k$ updates. A sample $\x_j$, $0\leq j\leq k-1$, first affects
$\w_{j+1}$ through
\[
D_{\x_j}F_{j+1}=-\eta\M(\w_j,\x_j).
\]
Each subsequent update propagates this change through its
Jacobian with respect to the current parameter.
Repeated application of the chain rule yields $D_{\x_{k-1}}F_k(\z)
=-\eta \M(\w_{k-1},\x_{k-1})$ and 
\[
D_{\x_j}F_k(\z)
=
-\eta\A_{k-1}\cdots\A_{j+1}\M(\w_j,\x_j),
\qquad \text{for}\quad j=0,\ldots,k-2.
\]
Collecting these derivatives gives
the block structure of $DF_k(\z)=-\M_k(\z)$:
\rev{\begin{equation}\label{eq:Mk}
\M_k(\z):=
\begin{bmatrix}
\eta \A_{k-1} \A_{k-2}\cdots \A_{1} \M(\w_0,\x_0),
&
\eta \A_{k-1} \A_{k-2}\cdots \A_{2} \M(\w_1,\x_1),
&
\cdots,
&
\eta \M(\w_{k-1},\x_{k-1})
\end{bmatrix}\end{equation}}

To extend the one-step volume argument to $k$ updates, we first estimate
the variation of $DF_k$ in a neighborhood of the reference data sequence.
For one update, $\w_0$ is fixed, and \textbf{A1} directly
gives $\|DF_1(\x)-DF_1(\x')\|
\leq\eta L\|\x-\x'\|$.
For multiple updates, a perturbation of an earlier sample
also changes the intermediate parameters at which the
derivatives of subsequent updates are evaluated.
The following lemma accounts for the propagation of these
changes and establishes a corresponding bound on the
variation of $DF_k$.

\begin{lem}[Lipschitz bound for the $k$-step Jacobian]
\label{lem:kstep-seconvar}
Assume \textbf{A1}--\textbf{A2}. Fix $k\geq1$ and the initial parameter
$\w_0\in \mathcal{D}_1$. Define $\A_t:=\I-\eta\H(\w_t,\x_t)$. Suppose that for $1\leq j<i\leq k$ there are constants
$\Pi_{i,j}\geq0$ such that
\begin{equation}\label{eq:kstep-product-bound}
\|\A_{i-1}\cdots\A_j\|\leq\Pi_{i,j}
\end{equation}
along every trajectory driven by a sequence in $\mathcal{D}_2^k$, and $\Pi_{i,i}=1$.
Then 
\begin{equation}\label{eq:kstep-seconvar-simple}
\|DF_k(\z)-DF_k(\z')\|
\leq 2C_k\|\z-\z'\|,
\qquad \z,\z'\in \mathcal{D}_2^k,
\end{equation}
where one may take
\begin{equation}\label{eq:Ck-def}
C_k
=
\frac{\eta L}{2}
\max_{0\leq j<k}
\left\{
\Pi_{k,j+1}
+
(\eta B_M)^2
\sum_{t=j+1}^{k-1}\Pi_{k,t+1}
\sum_{\ell=0}^{t-1}\Pi_{t,\ell+1}^2
\right\}.
\end{equation}
\end{lem}
\begin{proof}[Proof sketch]
For $\z=(\x_0,\ldots,\x_{k-1})\in \mathcal{D}_2^k$ and
$\h=(\bm\delta_0,\ldots,\bm\delta_{k-1})\in\Rn^{kd}$,
denote their first $t$ blocks by $\z_{t-1}$ and
$\h_{t-1}$, respectively, for $1\le t\le k$.
Since $\w_0$ is fixed, the derivative contribution from
$F_0$ is zero. Differentiating the update at time $t$
with respect to $\z_t$ gives
\[
DF_{t+1}(\z_t)\h_t
=
\A_t DF_t(\z_{t-1})\h_{t-1}
-\eta\M(\w_t,\x_t)\bm\delta_t.
\]
Iterating this identity and applying
\eqref{eq:kstep-product-bound} and Cauchy--Schwarz yields
\[
\|DF_t(\z_{t-1})\h_{t-1}\|^2
\leq
(\eta B_M)^2
\left(\sum_{\ell=0}^{t-1}\Pi_{t,\ell+1}^2\right)
\sum_{j=0}^{t-1}\|\bm\delta_j\|^2.
\]
Applying the fundamental theorem of calculus to $\w_t-\w_t'$ using in $DF_t$ at $\z_{t-1}-\z'_{t-1}$ gives the same bound on
$\|\w_t-\w'_t\|^2$ with $\bm\delta_j$ replaced by
$\x_j-\x'_j$.

Next, subtracting the recursive derivative identities
along $\z$ and $\z'$ separates the variation of $DF_{t+1}$
into the propagated variation of $DF_t$ and the variation
of $\J$ at the current update. Iterating this difference
identity and applying \textbf{A1},
\eqref{eq:kstep-product-bound}, and Cauchy--Schwarz gives
\begin{align*}
\|(DF_k(\z)-DF_k(\z'))\h\|\leq &\eta L
\left[
\sum_{t=0}^{k-1}\Pi_{k,t+1}
\bigl(\|\w_t-\w'_t\|^2+\|\x_t-\x'_t\|^2\bigr)
\right]^{1/2}\\
&\qquad\times
\left[
\sum_{t=0}^{k-1}\Pi_{k,t+1}
\bigl(\|DF_t(\z'_{t-1})\h_{t-1}\|^2
+\|\bm\delta_t\|^2\bigr)
\right]^{1/2}.
\end{align*}
Substituting the estimates we have already had for $\|\w_t-\w_t'\|$ and $\|DF_t(\z'_{t-1})\h_{t-1}\|$, one can bound the two sums by
$\frac{2C_k}{\eta L}\|\z-\z'\|^2$ and
$\frac{2C_k}{\eta L}\|\h\|^2$, respectively.
Consequently,
\[
\|(DF_k(\z)-DF_k(\z'))\h\|
\leq 2C_k\|\z-\z'\|\,\|\h\|.
\]
Taking the supremum over all unit vectors $\h$
completes the proof. The full proof is in Appendix~\ref{app:DF}.
\end{proof}
\begin{rem}\label{rem:alpha}
Taking $\|\A_t\|\le\alpha:=1 + \eta B_H$ at every
step leads to 
\[
C_k
=
\frac{\eta L}{2}
\left[
\alpha^{k-1}
+
\left(\eta B_M\right)^2
\frac{(\alpha^k-1)(\alpha^{k-1}-1)}
{(\alpha-1)(\alpha^2-1)}
\right].
\]
If $f(\cdot,\x)$ is convex on $\mathcal{D}_1$ for every
$\x\in \mathcal{D}_2$, then \textbf{A2} gives
$
\bm 0\preceq\H(\w,\x)\preceq B_H\I$.
For $0<\eta\le2/B_H$, $\|\A_t\|\leq1$. Thus, condition
\eqref{eq:kstep-product-bound} holds with $\Pi_{i,j}=1$.
Consequently,
\[
C_k
=
\frac{\eta L}{2}
\left[
1+\frac{\left(\eta B_M\right)^2k(k-1)}{2}
\right].
\]
Note that we can relax the convexity and still obtain a constant $C_k$ of the same order $\cO(k^2)$.


\end{rem}
By Lemma~\ref{lem:kstep-seconvar}, for any
$\z\in\cB_\rho(\z^\ast)$, we have $\|DF_k(\z)-DF_k(\z^\ast)\|\leq 2C_k\rho$.
Accordingly, the condition $2C_k\rho\leq\gamma_k/2$
plays the same role as $\eta L\rho\leq\gamma/2$
in the one-step analysis. We now present the corresponding
local and global volume estimates.

\begin{proposition}[Local volume estimate for $k$-step forging]
\label{prop:k-local}
Assume \textbf{A1}--\textbf{A3}. Fix $k\geq1$, a reference sequence
$\z^\ast\in \mathcal{D}_2^k$. Suppose that at
least $q\geq1$ singular values of $\M_k(\z^\ast)$ are at least
$\gamma_k$, and write $r=kd-q$. Let $C_k$ be the constant as in
Lemma~\ref{lem:kstep-seconvar}. For every $\epsilon>0$ and every
$\rho>0$ satisfying $2C_k\rho\leq\gamma_k/2$,
\[
\mu_{kd}\!\left(
S_\epsilon(\w_0,\z^\ast)\cap\mathcal B_\rho(\z^\ast)
\right)
\leq
\omega_r\rho^r\,\omega_q
\left(\frac{2\epsilon}{\gamma_k}\right)^q.
\]
\end{proposition}
\begin{proof}
    The proof is the same as for the one-step local volume estimate in \Cref{prop:one-step-local-volume} but extended in $\Rn^{kd}$. We leave the details \RSnew{to} Appendix~\ref{app:kstep-local}.
\end{proof}

\RSnew{The same estimate holds with $\mathcal B_\rho(\z^\ast)$ replaced
by $\mathcal B_\rho(\bar{\z})$ for any $\bar{\z}\in \mathcal{D}_2^k$,
provided at least $q$ singular values of $\M_k(\bar{\z})$
are at least $\gamma_k$.
As in the one-step case, the target $F_k(\z^\ast)$ remains fixed.}
Next we apply the same covering argument as we do in estimating the volume of one-step forging set to the volume estimate of the $k$-step forging set.

\begin{thm}[Global volume estimate for $k$-step forging]
\label{thm:k-global}
Assume \textbf{A1}--\textbf{A3}. Fix $k\geq1$ and
$\z^\ast\in \mathcal{D}_2^k$, and write $q_k=kd-r_k$. Let $\tau>0$ and
$\c\in \mathcal{D}_2$ satisfy $\mathcal B_\tau(\c)\subset \mathcal{D}_2$.
For every $\epsilon>0$ and every $\rho>0$ satisfying
$2C_k\rho\leq\gamma_k/2$,
\[
\frac{\mu_{kd}\!\left(S_\epsilon(\w_0,\z^\ast)\right)}
     {\mu_{kd}(\mathcal{D}_2^k)}
\leq
\min\left\{
1,\,
\frac{\omega_{r_k}\omega_{q_k}}{\omega_{kd}}
\left(2+\frac{\rho}{\tau}\right)^{kd}
\left(\frac{2\epsilon}{\gamma_k\rho}\right)^{q_k}
\right\}.
\]
\end{thm}

\begin{proof}
The product domain $\mathcal{D}_2^k$ contains the $kd$-dimensional ball of radius
$\tau$ centered at $(\c,\ldots,\c)$. Indeed, any sequence in this ball
has each of its $k$ components within distance $\tau$ of $\c$.
Since $\mathcal{D}_2^k$ is compact and convex, Lemma~\ref{lem:packing} applied
to a maximal $\rho$-separated set
$\{\z_i\}_{i=1}^{N_\rho}\subset \mathcal{D}_2^k$ gives
\[
\mathcal{D}_2^k\subseteq\bigcup_{i=1}^{N_\rho}\mathcal B_\rho(\z_i),
\qquad
N_\rho\leq
\left(\frac{2}{\rho}+\frac{1}{\tau}\right)^{kd}
\frac{\mu_{kd}(\mathcal{D}_2^k)}{\omega_{kd}}.
\]

At center $\z_i$, let $r_i$ be the number of input singular values of
$\M_k(\z_i)$ strictly below $\gamma_k$. By \textbf{A3}, $r_i\leq r_k$,
so $\M_k(\z_i)$ has at least $kd-r_i\geq q_k$ singular values at least
$\gamma_k$. Choosing $q=q_k$ in Proposition~\ref{prop:k-local} leaves
exactly $r_k$ complementary coordinates at every center. With the same
target $F_k(\z^\ast)$ throughout the cover, we obtain
\[
\begin{aligned}
\mu_{kd}\!\left(S_\epsilon(\w_0,\z^\ast)\right)
&\leq
\sum_{i=1}^{N_\rho}
\mu_{kd}\!\left(
S_\epsilon(\w_0,\z^\ast)\cap\mathcal B_\rho(\z_i)
\right)\leq
N_\rho\,\omega_{r_k}\rho^{r_k}\,\omega_{q_k}
\left(\frac{2\epsilon}{\gamma_k}\right)^{q_k}.
\end{aligned}
\]
Substituting the bound for $N_\rho$ and using $r_k+q_k=kd$ gives
\[
\left(\frac{2}{\rho}+\frac{1}{\tau}\right)^{kd}\rho^{r_k}
=
\left(2+\frac{\rho}{\tau}\right)^{kd}\rho^{-q_k}.
\]
Dividing by $\mu_{kd}(\mathcal{D}_2^k)$ gives the  first bound. The second one follows from $S_\epsilon(\w_0,\z^\ast)\subseteq \mathcal{D}_2^k$.
\end{proof}

\section{Probability of forging by random sampling}\label{sec:prob-estimate}
In this section, we convert the volume estimate of the forging set into a probability bound. \rev{As in \cite{dixit2025measure}}
, the argument separates sequences inside the domain $\mathcal{D}_2^k$, where the volume estimate applies, from those outside the domain, where the probability is controlled by a tail assumption. We start by introducing the setup and assumptions used throughout this section.

Let $P$ be a probability measure on $\Rn^d$ with density
\[p(\x) = Z^{-1}e^{-\phi(\x)}, \qquad Z = \int_{\mathbb R^d}e^{-\phi(\x)}\,d\x>0,\]
where $\phi:\Rn^d\to\Rn$ is continuous. Consider independently sampling $k$ data points from the same distribution
\[
\x_0,\ldots,\x_{k-1}\overset{\mathrm{i.i.d.}}{\sim}P,
\qquad
\z=(\x_0,\ldots,\x_{k-1}).
\]
The resulting sequence has distribution \(P^{\otimes k}\), with density
\[
p_k(\z)=Z^{-k}e^{-\Phi(\z)},
\qquad
\Phi(\z)=\sum_{t=0}^{k-1}\phi(\x_t).
\]
We make the following distributional assumptions.

\textbf{P1.} The function $\phi$ is locally Lipschitz on $\mathbb{R}^d$. 
In particular, on the compact, convex domain $\mathcal{D}_2$, there exists $L_\phi>0$ such that $|\phi(\x)-\phi(\y)| \le L_\phi \|\x-\y\|$ for $ \x,\y\in \mathcal{D}_2$.

\textbf{P2.} There exist constants $C_{\rm tail} \ge 0$ and $w>0$ such that
\[
P\big(\mathbb{R}^d \setminus \mathcal{D}_2\big)
\le
C_{\rm tail} e^{-d_0^w},
\qquad
d_0 := \sup\{r>0 : \overline{\mathcal{B}_r(\c)} \subseteq \mathcal{D}_2\}
\]
where \(\c\) is the center of the ball contained in \(\mathcal{D}_2\).

Under \textbf{P1}, $\Phi$ is Lipschitz on $\mathcal{D}_2^k$ with constant
$\sqrt{k}\,L_\phi
$. Indeed, for distinct $\z_1 :=(\x_1,...,\x_k)$ and $\z_2:=(\y_1,...,\y_k)$ in $\mathcal{D}_2^k$,
by the triangle inequality, \textbf{P1} and the Cauchy--Schwarz inequality,
\[
|\Phi(\z_1)-\Phi(\z_2)|
\le\sum_{i=1}^{k}|\phi(\x_i)-\phi(\y_i)|
\le L_\phi\sum_{i=1}^{k}\|\x_i-\y_i\|
\le\sqrt{k}\,L_\phi\|\z_1-\z_2\|.
\]
The next theorem provides a probability estimate of forging by random sampling given the volume estimate in \Cref{thm:k-global}.
\begin{thm}[Probability bounds of sampling to forge]\label{thm:prob-k}
Assume \textbf{A1}--\textbf{A3} and \textbf{P1}--\textbf{P2}. Fix $k\ge1$, $\w_0\in \mathcal{D}_1$ and $\z^\ast\in \mathcal{D}_2^k$. Assume that $\mathcal{D}_2\subset\mathbb{R}^d$ is compact and convex, and that
$\mathcal{B}_\tau(\c)\subset \mathcal{D}_2$ for some $\c\in\mathbb{R}^d$ and $\tau>0$.
With $C_k>0$ from \Cref{lem:kstep-seconvar}, \vchange{write $q_k=kd-r_k$ and fix $\rho>0$ with $2C_k\rho\le\gamma_k/2$. Then for every $\epsilon>0$}, 
\begin{align}\label{eq:k-prob-bound}
&\mathbb P_{\z\sim P^{\otimes k}}
\left(
\|\w_k(\z)-\w_k(\z^\ast)\|\le\epsilon
\right)\le
C'_{k,\mathcal{D}_2,\gamma_k,\rho}\epsilon^{\vchange{q_k}}
+kC_{\mathrm{tail}}e^{-d_0^w},
\end{align}
where
\[
C'_{k,\mathcal{D}_2,\gamma_k,\rho}
:=
e^{kL_\phi\operatorname{diam}(\mathcal{D}_2)}
\vchange{\frac{\omega_{r_k}\omega_{q_k}}{\omega_{kd}}
\left(2+\frac{\rho}{\tau}\right)^{kd}
\left(\frac{2}{\gamma_k\rho}\right)^{q_k}}.
\]

\end{thm}

\begin{proof}[Proof sketch]
\rev{The proof extends the density comparison and
tail decomposition argument in
\cite[Appendix~C.2]{dixit2025measure}
to the product distribution $P^{\otimes k}$.} Split the forging event according to whether the sampled sequence belongs to $\mathcal{D}_2^k$. On this domain, the log-Lipschitz condition bounds the ratio of the largest and smallest values of the product density by $e^{kL_\phi\operatorname{diam}(\mathcal{D}_2)}$. Normalization then bounds the density by this factor divided by $\mathrm{vol}_{\mathbb R^{kd}}(\mathcal{D}_2^k)$, so \Cref{thm:k-global} controls the contribution inside the domain. A union bound over the $k$ samples and \textbf{P2} control the contribution outside by $kC_{\mathrm{tail}}e^{-d_0^w}$. Adding these contributions proves the probability bound. The full proof is in Appendix~\ref{app:proof-probability}.
\end{proof}

\begin{rem}[Compact support and the tail term]
    To \rev{handle} compactly supported distributions, it suffices to assume that \(P\) has a density \(p\) that is positive and log-Lipschitz on \(\mathcal{D}_2\), without imposing this condition outside \(\mathcal{D}_2\). Under this modified assumption, if \(P(\mathcal{D}_2)=1\), then \(C_{\mathrm{tail}}=0\) and the tail term vanishes. 
\end{rem}

\section{Auditing}\label{sec:audit}
In this section, we develop a sequential auditing procedure for detecting forging over a fixed horizon $T$. Given a sequence of tolerances $\{\epsilon_t\}_{t=1}^T$, the probability bound controls the likelihood that a trajectory generated by independent sampling lies within $\epsilon_t$ of the fixed reference at iteration $t$. 
The auditor compares the observed and reference parameters at each iteration and assigns a score according to their distance. These scores are combined into an accumulated evidence process, which increases when the trajectories are close and remains unchanged when they are sufficiently far apart. The audit rejects the hypothesis that the trajectory is produced by independently and randomly sampling the data point once the accumulated evidence reaches a prescribed threshold. The tolerances and threshold are chosen jointly to control the probability of false rejection over the horizon.

\subsection{Setup}
\rev{Fix $\mathcal{D}_2$. Let $\mathcal{P}$ denote the class of distributions satisfying distributional assumptions \textbf{P1}--\textbf{P2} \RSnew{with fixed common constants
$L_\phi$, $C_{\mathrm{tail}}$, and $w$}.}
Fix an initial parameter $\w_0=\w_0^\ast$ and a reference sequence
$\z^\ast=(\x_0^\ast,\ldots,\x_{T-1}^\ast)$, with reference trajectory
$\{\w_t^\ast\}_{t=0}^T$. Both the reference and the observed trajectories follow the same update rule
\[
\w_{t+1}=\w_t-\eta\nabla_{\w}f(\w_t,\x_t),
\qquad t=0,\ldots,T-1.
\]
We consider the hypotheses
\begin{itemize}
    \item $H_0$: the samples $\x_0,\ldots,\x_{T-1}$ are drawn randomly and independently from $P \in\mathcal P$.
    \item $H_1$: the samples are generated by an alternative mechanism with joint law $Q\ne P^{\otimes T}$ for every $P\in\mathcal P$. 
\end{itemize}
The alternative includes forging mechanisms that seek to reproduce the reference trajectory using designated data, possibly depending on the landscape and the preceding observations. 

\RSnew{\begin{rem}
Note that the audit observes the parameter trajectory, but distinct sample distributions may induce
the same distribution on parameter trajectories. If an alternative induces the same
trajectory law as some $P^{\otimes T}$ under $H_0$, then the audit has the
same rejection probability under both. A rejection therefore provides evidence
against the independent sampling model in $H_0$. \end{rem}}


\subsection{Design of the accumulated evidence process}
\rev{At step $t$, let $\cR_t$ denote the distance between
the alternative and reference parameters. For a tolerance $\epsilon_t$
chosen in advance, our probability bound gives an upper bound on
$\mathbb P_{H_0}(\cR_t\leq\epsilon_t)$ when the alternative trajectory
is generated from $t$ independent samples. If this bound is small, a
match within $\epsilon_t$ is unlikely under the null. Thus, we can design the evidence process as follows.
An observed distance well above
$\epsilon_t$ contributes no evidence, while a distance just above $\epsilon_t$
contributes a small amount, with closer matches contributing more. We use
a smooth function to assign evidence\RSnew{, at each time $t$,} according to how the observed
distance compares with the chosen tolerance. 
\RSnew{We multiply the successive evidence factors so that evidence from an earlier match is kept when the trajectory leaves the tube and can accumulate again when it returns.}
For example, if $\cR_t$ is well
above $\epsilon_t$, the score at step $t$ is one, so the accumulated
evidence remains unchanged. We now formalize the details.}

For each step $t=1,\dots,T$, define $$\cR_t:=\|\w_t-\w_t^\ast\|$$ to be the observed difference between the reference parameter and the alternative.

\begin{figure}
    \centering
    \includegraphics[width=0.95\linewidth]{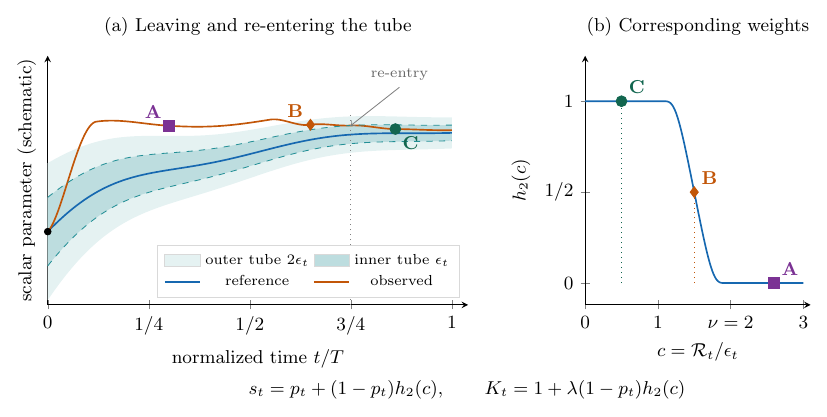}
    \caption{A trajectory and its score construction with $\nu=2$. The left panel shows an observed trajectory that leaves the inner $\epsilon_t$-tube and re-enters at $3T/4$. The lighter band extends to $2\epsilon_t$. The right panel shows the smooth function $h_2$ at representative normalized distances. The corresponding score is $s_t = p_t + (1-p_t)h_2(\cR_t/\epsilon_t)$.}\label{fig:funnel}
\end{figure}

For $\nu>1$, let $h_\nu(c)\in[0,1]$
\footnote{One possible choice is obtained from 
$
\psi(u)=
\begin{cases}
e^{-1/u}, & u>0,\\
0, & u\leq0,
\end{cases}
$
by setting
$
h_\nu(c)
=
\frac{\psi(\nu-c)}
{\psi(\nu-c)+\psi(c-1)}.
$}\label{ex:h} be a smooth non-increasing function such that
\[
h_\nu(c)=
\begin{cases}
1, & 0\leq c\leq1,\\
\in(0,1), & 1<c<\nu,\\
0, & c\geq\nu.
\end{cases}
\]
We choose $h_\nu$ so that $h_\nu'(c)<0$ for $c\in(1,\nu)$. For \RSnew{a} probability $p_t\in[0,1)$, define the mollified score
\RSnew{\begin{equation}\label{eq:mollified-score}
s_t
:=
p_t+(1-p_t)
h_\nu\left(\frac{\cR_t}{\epsilon_t}\right)
=
\begin{cases}
1, & \cR_t\leq\epsilon_t,\\
\sigma \in(p_t,1), & \epsilon_t<\cR_t<\nu\epsilon_t,\\
p_t, & \cR_t\geq\nu\epsilon_t.
\end{cases}
\end{equation}}
An $\epsilon_t$-match receives score $1$, and a near match receives a score between $p_t$ and $1$. Outside the larger neighborhood of radius $\nu\epsilon_t$, the score equals  $p_t$. Fig.~\ref{fig:funnel} shows an illustration. 

For $\lambda>0$, define the one-step evidence factor
\begin{equation}\label{eq:new-kernel-max}
K_t:=\max\{1, 1+\lambda(s_t - p_t)\}.
\end{equation}
So the one-step evidence can never fall below one. Since 
$s_t-p_t
=
(1-p_t)
h_\nu\left(\frac{\cR_t}{\epsilon_t}\right)
\geq0$,
the second argument of the maximum is always at least one. Thus, \eqref{eq:new-kernel-max} simplifies to
\begin{equation}\label{eq:new-kernel}
K_t
=
1+\lambda(1-p_t)
h_\nu\left(\frac{\cR_t}{\epsilon_t}\right).
\end{equation}
For convenience, let 
\[h_t := h_\nu(\cR_t/\epsilon_t)\in[0,1].\]
The accumulated evidence $M_t$ is defined by
\begin{equation}\label{eq:accumulated-evidence}
M_0:=1,
\qquad
M_t
:=
\prod_{s=1}^tK_s
=
\prod_{s=1}^t\left(1+\lambda(1-p_s) h_s\right).
\end{equation}
Because $0\le h_t\le1$, each factor satisfies
$1\le K_t\le1+\lambda(1-p_t)$. Consequently, the accumulated evidence is pathwise nondecreasing, with $1\le M_t\le\prod_{s=1}^t(1+\lambda(1-p_s))\le(1+\lambda)^t$.
For a fixed threshold $A>1$, define
\begin{equation}\label{eq:stopping-time}
\tau_A:=\inf\{t\in\{1,\ldots,T\}:M_t\ge A\},
\end{equation}
with $\inf\emptyset=\infty$. 
Since the accumulated evidence is nondecreasing,
\begin{equation}\label{eq:crossing-terminal}
\{\tau_A\le T\}
=
\left\{\max_{0\le t\le T}M_t\ge A\right\}
=
\{M_T\ge A\}.
\end{equation}
The audit rejects $H_0$ if $\tau_A\le T$. Otherwise, it returns no rejection at the prescribed horizon $T$. The
test is designed to detect repeated closeness within the prescribed tolerance $\{\epsilon_t\}$-tube. 

\subsection{Type I error control and rejection threshold}
We next control the probability that the audit falsely rejects the null under $H_0$. Since the accumulated evidence is nondecreasing, it suffices to bound the probability that its terminal value $M_T$ exceeds threshold $A$. 

We write $\Pn_{H_0}$ and $\En_{H_0}$ for probability and expectation under the null hypothesis of sampling. For each $t=1,\ldots,T$, let $\gamma_t>0$ and $r_t$ be spectral parameters on the admissible domain.
We retain the assumption that the thresholds $\gamma_t$ can be chosen so that $td-r_t\ge1$ throughout the horizon. Recall that from \Cref{thm:prob-k}, $\tau>0$ is the radius of an inscribed ball satisfying $\mathcal B_\tau(\mathbf c)\subset \mathcal{D}_2$ and the probability estimate \vchange{for every $\epsilon>0$, with $q_t=td-r_t$ and any fixed $0<\rho_t\le\gamma_t/(4C_t)$,} gives 
\begin{equation}\label{eq:audit-probability}\Pn_{H_0}\left(\cR_t\le\epsilon\right)\le C'_{t,\mathcal{D}_2,\gamma_t, \rho_t}\epsilon^{\vchange{q_t}}
+tC_{\mathrm{tail}}e^{-d_0^w},\end{equation}
where
\[
C'_{t,\mathcal{D}_2,\gamma_t,\rho_t}
=
e^{tL_\phi\operatorname{diam}(\mathcal{D}_2)}
\vchange{\frac{\omega_{r_t}\omega_{q_t}}{\omega_{td}}
\left(2+\frac{\rho_t}{\tau}\right)^{td}
\left(\frac{2}{\gamma_t\rho_t}\right)^{q_t}},\qquad \omega_{td}:=\frac{\pi^{td/2}}{\Gamma(td/2+1)}.
\]
The constant $C_t>0$ refers to the choice of constants in \Cref{lem:kstep-seconvar}. The general choice satisfies $C_t=\cO(\alpha^{2t})$ where $\alpha = 1+\eta B_H>1$. If $f(\cdot,\x)$ is convex on $\mathcal{D}_1$ for every $\x\in \mathcal{D}_2$ and $\eta B_H\le2$, one may instead choose $C_t=\mathcal O(t^2)$\RSnew{, see \Cref{rem:alpha}}.
\begin{thm}[Type~I error control condition]\label{thm:type1}
 \rev{Assume \textbf{A1}--\textbf{A3} and \textbf{P1}--\textbf{P2}.} Fix the horizon $T$, and test parameters $\lambda>0$ and $\nu>1$. Let $\tau_A$ be the stopping time for the rejection threshold $A$ and accumulated evidence $M_t$ so that $\tau_A=\inf\{t\in\{1,\ldots,T\}:M_t\ge A\}$. Let $\{\epsilon_t\}_{t=1}^T$ be a sequence of \vchange{prescribed positive tolerances}. For $\delta\in (0,1)$, the condition 
\begin{equation}\label{eq:type1-condition}
\lambda\sum_{t=1}^T
\left[C'_{t,\mathcal{D}_2,\gamma_t,\rho_t}(\nu\epsilon_t)^{\vchange{q_t}}
+tC_{\mathrm{tail}}e^{-d_0^w}\right]
\le\delta\log A
\end{equation}
ensures that $\mathbb P_{H_0}(\tau_A\le T)\le\delta$.
\end{thm}

\begin{proof}[Proof sketch]
Since $M_t$ is nondecreasing, crossing the threshold by time $T$ is equivalent to $\log M_T\ge\log A$. Each logarithmic increment is nonnegative, vanishes when $\cR_t\ge\nu\epsilon_t$, and is at most $\lambda$ otherwise. Taking expectations and applying the marginal matching bound \eqref{eq:audit-probability} at $\nu\epsilon_t$ therefore bounds $\En_{H_0}[\log M_T]$ by the left-hand side of \eqref{eq:type1-condition}. Markov's inequality divides this bound by $\log A$, giving the claimed Type~I error control. The full proof is in Appendix~\ref{app:proof-type1}.
\end{proof}

If the density is positive and log-Lipschitz on $\mathcal{D}_2$ and $P(\mathcal{D}_2) = 1$, the tail term vanishes and \eqref{eq:type1-condition} reduces to
\begin{equation}\label{eq:type1-condition-no-tail}
\lambda\sum_{t=1}^T
C'_{t,\mathcal{D}_2,\gamma_t,\rho_t}(\nu\epsilon_t)^{\vchange{q_t}}
\le\delta\log A.
\end{equation}
\RSnew{Choose $\epsilon_t$ small enough that
$C'_{t,\mathcal{D}_2,\gamma_t,\rho_t}\epsilon_t^{\vchange{q_t}}<1$ for every $1\le t\le T$, and d}efine
\begin{equation}\label{eq:p}
p_t :=p_t(\epsilon_t):=C'_{t,\mathcal{D}_2,\gamma_t,\rho_t}\epsilon_t^{\vchange{q_t}}.
\end{equation}
Condition \eqref{eq:type1-condition-no-tail} provides a lower bound on the choice of rejection threshold $A$,
\begin{equation}\label{eq:A-lower} \frac{\lambda}{\delta}\sum^T_{t=1}p_t(\nu\epsilon_t)\le\log A.
\end{equation}
This is a joint constraint on the tolerances and rejection threshold. It serves as a sufficient condition for Type I error control. 

\begin{rem}[Feasibility condition]\label{rem:feasibility}
    An auditor can impose an upper bound on the rejection threshold $A$ depending on the detection guarantee. For example, requiring rejection of every trajectory that remains within the prescribed tube yields $A\le M_T = \prod_{t=1}^T\bigl(1+\lambda(1-p_t)\bigr)$ or equivalently $\log A\le\sum_{t=1}^T\log\bigl(1+\lambda(1-p_t)\bigr)$.
Let $p\in(0,1)$ be a uniform upper bound on the probability bound for each iteration such that $p\ge p_t(\nu\epsilon_t)\ge p_t(\epsilon_t)$\footnote{One may choose $p$ to be the solution to $\lambda p = \delta\log\left(1+\lambda(1-p)\right)$.} for $t=1,\dots,T$. Then, a sufficient condition  regarding the choice of the rejection threshold $A$ satisfies $e^{\lambda Tp/\delta}\le A\le\left[1+\lambda(1-p)\right]^T$
provided $\lambda p\le\delta\log(1+\lambda(1-p))$ so that this interval is nonempty,
under which the false rejection rate is controlled by $\delta$ (\Cref{thm:type1}) and the test guarantees the rejection of every trajectory that remains $\epsilon_t$ close to the reference at each iteration. These requirements specify the minimum detection behavior expected of the test. The threshold and tolerances must therefore be chosen jointly so that the lower bound is compatible with the upper bounds associated with the desired detection guarantees.
\end{rem}

\begin{rem}[Alternative evidence]
    The evidence design can be adjusted to reflect particular detection
preferences. For example, an auditor may wish to assign greater
evidence to a trajectory that enters the matching tube after several
consecutive far points. \rev{We provide a such construction in Appendix~\ref{app:alt-evidence}.}
\end{rem}

\subsection{Dependence of the tolerance on the iteration}
In this section, we assume that the log-Lipschitz density is constrained within the domain and $P(\mathcal{D}_2)=1$. We next examine the restriction on the tolerances imposed by
Type I error control, and potentially by feasibility condition (\Cref{rem:feasibility}). \textcolor{blue}{Write $q_t:=td-r_t$.} Fix a threshold $A>1$. Since each
summand in \eqref{eq:A-lower} is nonnegative, this condition
implies
\begin{equation}\label{eq:cond-rate}
C'_{t,\mathcal{D}_2,\gamma_t, \rho_t}(\nu\epsilon_t)^{\textcolor{blue}{q_t}}
=p_t(\nu\epsilon_t)
\le\sum_{s=1}^T p_s(\nu\epsilon_s)
\le\frac{\delta\log A}{\lambda}.
\end{equation}
Define the tolerance upper bound for each step obtained from \eqref{eq:cond-rate} by
\begin{equation}\label{eq:tolerance-upper-bound}
\epsilon_t^\ast:=\frac1\nu
\left(\frac{\delta\log A}{\lambda C'_{t,\mathcal{D}_2,\gamma_t, \rho_t}}\right)^{\textcolor{blue}{1/q_t}}.
\end{equation}
Thus $\epsilon_t\le\epsilon_t^\ast$ is necessary for the sufficient condition to control Type~I error (\eqref{eq:A-lower}). \textcolor{blue}{Throughout this subsection, take $\rho_t=\gamma_t/(4C_t)$ and use the explicit choice of $C_t$ in \Cref{rem:alpha} for each case.}
Recalling $\alpha:=1+\eta B_H$. The next corollary describes the decay of this upper bound \textcolor{blue}{under \textbf{A3} in the regime $td-r_t=q>0$ for some constant $q$.} 

\begin{cor}[Fast leading decay rate]\label{cor:eps-decay-rate-A3}
Assume \textbf{A1}--\textbf{A3}. Fix $d$, the stepsize, the regularity and domain constants,
and the test parameters. Suppose 
$\gamma_t=\gamma t^{-v}$, with $\gamma>0$ and $v\ge0$.
Let $\epsilon_t^\ast$ be the tolerance upper bound defined
in \eqref{eq:tolerance-upper-bound}. Then, 
\[\epsilon_t^\ast\asymp\exp\!\left[\textcolor{blue}{-\left(2\log\alpha+
\frac{L_\phi\operatorname{diam}(\mathcal{D}_2)+d\log2}{q}\right)t
-\left(2v+\frac12\right)\log t}\right].\] If in addition $f(\cdot,\x)$ is convex on $\mathcal{D}_1$ for every
    $\x\in \mathcal{D}_2$, and $\eta B_H\le2$, 
    \[\epsilon_t^\ast\asymp\exp\!\left[\textcolor{blue}{-\frac{L_\phi\operatorname{diam}(\mathcal{D}_2)+d\log2}{q}\,t
-\left(2v+\frac52\right)\log t}\right].\]
\end{cor}
\begin{proof} Taking logarithms in \eqref{eq:tolerance-upper-bound} and using Stirling's
formula, $\gamma_t=\gamma t^{-v}$ and $C_t\asymp\alpha^{2t}$ or $C_t\asymp t^2$
under convexity gives expressions of $-\log\epsilon_t^\ast$. Substituting $q_t=q$ yields the results. The proof is in Appendix~\ref{app:proof-tolerance}.\end{proof}
Thus, when $td-r_t = q>0$, the tolerance upper bound $\epsilon_t^\ast$ decays \textcolor{blue}{exponentially} in $t$, both in
the general case and under convexity. This implies that as $t$ increases, \textcolor{blue}{in order to satisfy the sufficient Type~I error condition \eqref{eq:A-lower}}, one must restrict $\epsilon_t$ \textcolor{blue}{to be at most exponentially small} in $t$, which then restricts the matching region the test is able to detect for forging \textcolor{blue}{and it can motivate working with a smaller horizon $T$}. Fortunately, under stronger assumptions on the exponent $td-r_t$, we can obtain a slower decay rate in $\epsilon_t^\ast$. 

\textbf{A3'.}
Fix a horizon $T\ge1$. Assume that there exists $\beta\in(0,1]$
such that, for every $1\le t\le T$, the constants $\gamma_t>0$
and $r_t$ in \textbf{A3} can be chosen so that $td-r_t\ge\beta td$.

Since $td-r_t\le td$, a fixed positive fraction gives the largest possible order of growth of $td-r_t$. As a result, $\epsilon_t^\ast$
decays exponentially in $t$ in the general case and polynomially
in $t$ under convexity. We present these results below.
\begin{cor}[Slower leading decay rate]\label{cor:eps-decay-rate}
Assume \textbf{A1}--\textbf{A2} and \textbf{A3'} with some $\beta\in(0,1]$. Fix $d$, the stepsize, the regularity and domain constants,
and the test parameters. Suppose 
$\gamma_t=\gamma t^{-v}$, with $\gamma>0$ and $v\ge0$. 
Let $\epsilon_t^\ast$ be the tolerance upper bound defined
in \eqref{eq:tolerance-upper-bound}. Then, 
    $
    \epsilon_t^\ast
    \asymp
    \exp\!\left[
        \textcolor{blue}{-2t\log\alpha
        -2v\log t}
    \right]$.
If $f(\cdot,\x)$ is convex on $\mathcal{D}_1$ for every
    $\x\in \mathcal{D}_2$, and $\eta B_H\le2$,
    then 
    $
    \epsilon_t^\ast
    \asymp
    t^{\textcolor{blue}{-(2+2v)}}$.
\end{cor}
\begin{proof}Substituting $q_t\ge\beta td$ into the general expression of $-\log\epsilon_t^\ast$ yields the results. See Appendix~\ref{app:proof-tolerance}.\end{proof}

As shown in \Cref{cor:eps-decay-rate}, when at least $\beta td$ directions have singular values at or above
$\gamma_t$, the tolerance upper bound
$\epsilon_t^\ast$ can decay slowly. Since $\M_t$ has only $n$ rows, \RSnew{maintaining} this fraction
through step $T$ requires $\beta Td\le n$. 
The next proposition shows that \RSnew{if $
\|\I-\eta\H(\w_s,\x_s)\|
$ is uniformly bounded}, then \RSnew{maintaining} at least $\beta td$ directions
 requires $\gamma_t$ to be at most a constant times $t^{-1/2}$
throughout the audit horizon.
\begin{proposition}\label{prop:positive-fraction-threshold}
Assume \textbf{A1--A2}, and \textbf{A3'} with $\|\M(\w,\x)\|\le B_M$ on $\mathcal{D}_1\times \mathcal{D}_2$. Suppose $\|\I-\eta \H(\w_s,\x_s)\|\le a$ for some $0\le a<1$, uniformly over admissible trajectories in the domain and $0\le s<T$. Then for $1\le t\le T$, 
\[
\gamma_t\le\eta B_M\sqrt{\frac{1-a^{2t}}{\beta t(1-a^2)}}
\le\frac{\eta B_M}{\sqrt{\beta(1-a^2)t}}.
\]
\end{proposition}
\begin{proof}[Proof sketch]
The block associated with $\x_s$ has operator norm at most $\eta a^{t-1-s}B_M$ and squared Frobenius norm at most $\eta^2d a^{2(t-1-s)}B_M^2$. Summing over the blocks yields
$\|\M_t\|_F^2\le\eta^2dB_M^2\sum_{j=0}^{t-1}a^{2j}
=\eta^2dB_M^2(1-a^{2t})/(1-a^2)$.
Since the square of the Frobenius norm is the sum of the square of singular values, if at least $\beta td$ singular values exceed or equal $\gamma_t$, their squared sum is at least $\beta td\gamma_t^2$. Rearranging gives the claimed restriction on $\gamma_t$. The detailed proof is in Appendix~\ref{app:proof-gamma}.
\end{proof}
Since our results in \Cref{thm:type1}, \Cref{cor:eps-decay-rate-A3}, \Cref{cor:eps-decay-rate} and \Cref{prop:positive-fraction-threshold} depend on how singular values of $\M_t$ evolves with $t$, we examine these dynamics more closely in the next section.

\section{Singular values along the trajectory}\label{sec:sing}
\rev{In addition to analyzing the dynamics of the singular values of the multi-step second-variation matrix, we give examples of loss functions that satisfy our main assumption,  \textbf{A3}. This shows that there is a non-trivial class of problems where one can always find $\gamma_t$ such that $td-r_{\gamma_t}\RSnew{\geq} q>0$ for some constant $q$.}

\subsection{Dynamics of the multi-step second-variation matrix}
Recall that $\A_t=\I-\eta\H(\w_t,\x_t)$. In this section, $\M_t$ denotes the multi-step matrix $\M_t(\x_0,\ldots,\x_{t-1})$, while $\M(\w_t,\x_t)$ denotes the one-step mixed derivative. We keep its arguments to distinguish the new block from the full matrix. Then, the second variation matrix can be written iteratively as 
\begin{equation}\label{eq:spectral-recursion}
\M_{t+1}=[\A_t\M_t,\ \eta\M(\w_t,\x_t)].
\end{equation}
Throughout this section, the singular values of a matrix $\mathbf{A}$ are indexed in
nonincreasing order, so that
$\sigma_1(\mathbf{A})\ge\sigma_2(\mathbf{A})\ge\cdots\ge0$.
The following proposition bounds the singular values after an additional update.
\begin{proposition}\label{prop:spectral-update}
    For $t\ge1$, the recursion \eqref{eq:spectral-recursion} gives $\sigma_j(\M_{t+1})
\ge
\max\bigl\{
    \sigma_j(\A_t\M_t),\,
    \eta\,\sigma_j(\M(\w_t,\x_t))
\bigr\}$.
\end{proposition}
\begin{proof}
By the block recursion \eqref{eq:spectral-recursion},
\begin{equation}\label{eq:M-gram}
\M_{t+1}\M_{t+1}^{\top}
=
(\A_t\M_t)(\A_t\M_t)^{\top}
+\eta^2\M(\w_t,\x_t)\M(\w_t,\x_t)^{\top}.
\end{equation}
Both summands are positive semidefinite, so the left-hand side
dominates each summand in the positive semidefinite order.
By the Courant--Fischer theorem, its $j$-th largest eigenvalue
is therefore at least the $j$-th largest eigenvalue of either
summand. Taking square roots gives the results. 
\end{proof}

Therefore, the effect of a new data point depends on how its columns relate to the
column space of $\A_t\M_t$. If $\A_t$ is invertible, it preserves the rank
of the earlier blocks. Adding the new block gives
\[
\rank\M_t\le\rank\M_{t+1}\le\min\{n,\rank\M_t+d\}.
\]
When every column of $\M(\w_t,\x_t)$ already belongs to the column space
of $\A_t\M_t$, the new \rev{block may increase the singular values associated with existing directions without increasing the rank.} 
If the two column spaces
are linearly independent, all directions contributed by the new block are
independent of the earlier ones, and the rank increases by
$\rank\M(\w_t,\x_t)$. These statements follow from the fact that the column
space of the concatenated matrix in \eqref{eq:spectral-recursion} is the
sum of the two column spaces.

\rev{However, rank growth alone does not ensure that the new singular values exceed a certain threshold. For instance, contraction through $\A_t$ can shrink existing singular directions, but the new block alone always gives $\sigma_j(\M_{t+1})\ge\eta\sigma_j(\M(\w_t,\x_t))$.
In other words, how a new data point changes the number of singular values above a given threshold depends on which directions it introduces and how large its singular values are along them. Therefore, beyond the lower bound from the newest block, the singular values
of $\M_t$ follow no general pattern as $t$ grows. Depending on the data and
the loss, the number of singular values above a given threshold can grow,
stay the same, or shrink. Guarantees such as \textbf{A3} thus require extra
assumptions on the data or the loss, which we provide for two classes of
losses in the next section.}

\subsection{Second variation with a fixed positive count on strong directions}\label{sec:positive-lower-spectral}
\RSnew{In this section, we provide two classes of loss functions 
for which there exists $\gamma>0$ and $q \geq 1$, both independent of $t$, such that at least $q$ singular values of $\M_t$ are at least $\gamma$ at every iteration.}

The main idea is to ensure a positive lower bound on the $q$-th singular value of $\M$, as it supplies as the newest block to the variation matrix $\M_{t+1}=[\A_t\M_t,\ \eta\M(\w_t,\x_t)]$. We first consider losses whose parameter gradients depend affinely
on the data through a fixed linear map. Their mixed derivatives are
constant. \rev{An example is the multiclass logistic loss, with logits $\w$ and
one-hot label $\x$~\cite{blondel2020learning}. This form also arises in maximum likelihood estimation for exponential families~\cite{wainwright2008graphical}}. 
\begin{proposition}\label{prop:bilinear-spectrum}
Let $f(\w,\x)=h(\w)+\w^\top\B\x$, 
 where $\B\in\mathbb R^{n\times d}$ and $\rank(\B)=q\ge1$. Suppose that $h$ is twice continuously differentiable on an open neighborhood of $\mathcal{D}_1$.
Along every trajectory remaining in $\mathcal{D}_1$,
\[
\sigma_q(\M_t)\ge\eta\sigma_q(\B)>0,\qquad t\ge1.
\]
Thus \textbf{A3} holds with $r_t=td-q$ and $\gamma_t=\eta\sigma_q(\B)$ whenever all admissible trajectories remain in $\mathcal{D}_1$. 
\end{proposition}
\rev{We present the full proof in Appendix~\ref{app:proof-bil}.}

Another class of losses for which \textbf{A3} holds involves kernel features. \rev{Quadratically regularized predictors of the form $\w^\top\psi(\x)$ are
standard in kernel methods~\cite{scholkopf2001generalized}. In particular, the paired
sine and cosine Fourier features used in~\cite{sutherland2015error} satisfy the feature assumptions below whenever
their frequency vectors span $\mathbb R^p$.
} Let $X\subset\mathbb R^p$ be compact and convex with nonempty interior, let $\psi:X\to\mathbb R^n$ be $\mathcal{C}^2$ on a neighborhood of $X$.
For data pair $(\x,y)$, suppose $\ell(\cdot,y)\in \mathcal{C}^2$, and consider
\begin{equation}\label{eq:feature-loss}
f_y(\w,\x)=\ell(\w^\top\psi(\x),y)+\frac{\lambda}{2}\|\w\|^2,
\qquad
\|\psi(\x)\|=1,\quad D\psi(\x)^\top D\psi(\x)\succeq\mu^2 \I_p,
\end{equation}
where $\lambda,\mu>0$ and the normalization holds on the neighborhood. The associated kernel is $K(\x,\x')=\psi(\x)^\top\psi(\x')$. 

\rev{Write $s=\w^\top\psi(\x)$. Then,  $\w_{t+1} = 
(1-\eta\lambda)\w_t - \eta \partial_s \ell(s,y)\psi(\x)$. If $\partial_s \ell(s,y)=0$ the update is independent of, and carries no information about $(\x, y)$. So there is little to unlearn in that step. The next proposition justifies \textbf{A3} when $|\partial_s \ell(s,y)|>0$.}

\begin{proposition}\label{prop:kernel-spectrum}
Assume the feature conditions in \eqref{eq:feature-loss}, and $\|\w\|\le R$. Write $s=\w^\top\psi(\x)$. 
\begin{enumerate}
\item[(i)] \textbf{Fixed label responses.}
Let $d=p$, so only the inputs vary. 
Suppose 
$|\partial_s\ell(s,y)|\ge c>0$. 
Then \textbf{A3} holds for every $t\ge1$ with $r_t = td-p$ and $\gamma_t=\eta c\mu$.
\item[(ii)] \textbf{Variable responses.} Let $d=p+1$, with $(\x,y)\in X\times I$ for a compact interval $I$ with nonempty interior. For a square loss $\ell(s,y) = \frac12(s-y)^2$, suppose $|s-y|\ge\delta>0$. Then \textbf{A3} holds for every $t\ge1$ with
\[
r_t = td -p-1,\qquad
\gamma_t=\eta\min\{\mu,1\}\frac{\delta}{\sqrt{\delta^2+1+R^2}}.
\]
\end{enumerate}
\end{proposition}


\rev{The full proof is in Appendix~\ref{app:kernel}.}
\begin{cor}[Ridge-regularized kernel logistic regression]\label{cor:ridge}
    Assume the feature conditions in \eqref{eq:feature-loss}.
For a fixed label $y\in\{-1,1\}$, consider
\[
f_y(\w,\x)
=
\log\!\left(1+e^{-y\w^\top\psi(\x)}\right)
+\frac{\lambda}{2}\|\w\|^2,
\qquad \lambda>0.
\]
Suppose $\w_0=\bm 0$ and $0<\eta\le\frac{1}{\lambda+1/4}$. Then every admissible input sequence generates iterates satisfying $\|\w_t\|\le R = \frac{1}{2\lambda}$ for $t\ge0$. Consequently, \textbf{A3} holds with $q=p$, $r_t = (t-1)p$ and $\gamma_t = \frac{\eta\mu}{1+\exp(1/(2\lambda))}$.
\end{cor}
\rev{This concrete example follows from \Cref{prop:kernel-spectrum} \textup{(i)}. The full proof is in Appendix~\ref{app:kernel}.}

\section*{AI Use Statement}
The authors acknowledge the use of OpenAI ChatGPT/Codex in the development of this work. In particular, it assisted us in sharpening the upper bound on the volume of the $k$-step forging set from $\mathcal{O}(\epsilon^{q_k/2})$ to $\mathcal{O}(\epsilon^{q_k})$, with the former bound appearing in the first version (v1) of this manuscript on arXiv. It also assisted in generating \Cref{fig:funnel}, constructing an example involving kernel-based loss functions. Additionally, it assisted in literature search and editing. The authors take full responsibility for the content presented in this work.

\section*{Acknowledgments}
RS thanks OpenAI for complimentary
access to ChatGPT for Academic Researchers.

\begin{appendices}
\section{Supporting lemma}
    \begin{lem}[Packing number]\label{lem:packing}
Let $D\subset\mathbb R^m$ be compact and convex with $\mathcal B_\tau(\c)\subset D$ for some $\tau>0$, and let $S\subseteq D$. Any $\rho$-separated set $\{\x_i\}_{i=1}^N\subset S$, meaning $\|\x_i-\x_j\|\ge\rho>0$ for $i\ne j$, satisfies
\[
N\le\left(\frac2\rho+\frac1\tau\right)^m\frac{\mathrm{vol}_{\mathbb R^m}(D)}{\omega_m}.
\]
If the set is maximal in $S$, then $S\subseteq\bigcup_{i=1}^N\mathcal B_\rho(\x_i)$.
\end{lem}
\begin{proof}
Since the points are $\rho$-separated, the balls
$\mathcal{B}_{\rho/2}(\x_i)$, $i=1,\dots,N$,
are pairwise disjoint.
Moreover,
$
\bigcup_{i=1}^N \mathcal{B}_{\rho/2}(\x_i)
\subset
D+\mathcal{B}_{\rho/2}(\mathbf{0}).
$
Therefore
\begin{equation}\label{eq:coverN0}
N\,\omega_m\left(\frac{\rho}{2}\right)^m
\le
\mathrm{vol}_{\mathbb{R}^m}\!\left(D+\mathcal{B}_{\rho/2}(\mathbf{0})\right),
\end{equation}
where
$
\omega_m
=
\mathrm{vol}_{\mathbb{R}^m}(\mathcal{B}_1(\mathbf{0}))
=
\frac{\pi^{m/2}}{\Gamma(m/2+1)}.
$
Let $\widetilde D=D-\c$. Then $\widetilde D$ is convex and
$\mathcal{B}_\tau(\mathbf{0})\subset\widetilde D$.
Set
$
t=\frac{\rho}{2\tau}$.
For any $\x\in\widetilde D$ and $\y\in\mathcal{B}_{\rho/2}(\mathbf{0})$ we have
$\|\y\|\le t\tau$, so there exists $\bm b\in\mathcal{B}_\tau(\mathbf{0})\subset\widetilde D$
such that $\y=t\bm b$.
Hence
\[
\x+\y
=
(1+t)
\left(
\frac{1}{1+t}\x+\frac{t}{1+t}\bm b
\right).
\]
Since $\widetilde D$ is convex, the vector in parentheses lies in $\widetilde D$,
so
$
\widetilde D+\mathcal{B}_{\rho/2}(\mathbf{0})
\subset
(1+t)\widetilde D$.
Thus
\[
\mathrm{vol}_{\mathbb{R}^m}(D+\mathcal{B}_{\rho/2}(\mathbf{0}))
=
\mathrm{vol}_{\mathbb{R}^m}(\widetilde D+\mathcal{B}_{\rho/2}(\mathbf{0}))
\le
(1+t)^m\mathrm{vol}_{\mathbb{R}^m}(D).
\]
Substituting into \eqref{eq:coverN0} and using
$
\frac{(1+t)^m}{(\rho/2)^m}
=
\left(1+\frac{\rho}{2\tau}\right)^m
\cdot
\left(\frac{2}{\rho}\right)^m
=
\left(\frac{2}{\rho}+\frac{1}{\tau}\right)^m
$
yields the bound. If the separated set is maximal in $S$, any point of $S$ outside all open $\rho$-balls could be added while preserving separation, a contradiction.
\end{proof}

\section{Proofs of the volume estimates}\label{app:vol-proofs}
\subsection{One-step local volume estimate}\label{app:local-vol-estimate-proof}
\begin{proof}[Proof of~\Cref{prop:one-step-local-volume}]
Choose $q$ orthonormal right singular vectors $\r_1,\ldots,\r_q$ of
$\M_1(\x^\ast)$ whose corresponding singular values
$\sigma_1,\ldots,\sigma_q$ are at least $\gamma$. Let $\U$ be the matrix
with columns $\r_1,\ldots,\r_q$, and let the columns of $\V$ form an
orthonormal basis of their orthogonal complement. In coordinates centered
at $\x^\ast$, write
\[
\x=\x^\ast+\U\u+\V\v,
\qquad
(\u,\v)\in\Rn^q\times\Rn^r,
\qquad
G(\u,\v):=F_1(\x^\ast+\U\u+\V\v).
\]
Since $DF_1(\x)=-\M_1(\x)$, the chain rule gives
\[
D_{\u}G(\u,\v)=-\M_1(\x^\ast+\U\u+\V\v)\U.
\]
In particular, if $\p_i$ is the left singular vector corresponding to
$\r_i$, then for every $\h=(h_1,\ldots,h_q)^\top\in\Rn^q$,
\begin{equation}\label{eq:M0-lower}
\|D_{\u}G(\bm 0,\bm 0)\h\|^2
=
\left\|\sum_{i=1}^q \sigma_i h_i\p_i\right\|^2
=
\sum_{i=1}^q \sigma_i^2h_i^2
\geq \gamma^2\|\h\|^2,
\end{equation}
where the second equality follows from the orthonormality of the $\p_i$.
Moreover, since $\M_1(\x)=\eta D_{\x}g(\w_0^\ast,\x)$, assumption
\textbf{A1} gives, for every $\x=\x^\ast+\U\u+\V\v$ in
$\mathcal{D}_2\cap\mathcal B_\rho(\x^\ast)$,
\begin{equation}\label{eq:grad-var}
\|D_{\u}G(\u,\v)-D_{\u}G(\bm 0,\bm 0)\|
\leq \eta L\|\x-\x^\ast\|
\leq \eta L\rho
\leq \frac{\gamma}{2}.
\end{equation}

Fix $\v$ and consider the slice
\[
A_{\v}:=
\bigl\{\u\in\Rn^q:
\x^\ast+\U\u+\V\v\in S_\epsilon\cap\mathcal B_\rho(\x^\ast)\bigr\}.
\]
Take $\u_1,\u_2\in A_{\v}$. By convexity of
$\mathcal{D}_2\cap\mathcal B_\rho(\x^\ast)$, the segment joining the corresponding
samples lies in this neighborhood. Integrating along the segment gives
\begin{align*}
G(\u_2,\v)-G(\u_1,\v)
&=D_{\u}G(\bm 0,\bm 0)(\u_2-\u_1)\\
&\quad+\int_0^1
\bigl[D_{\u}G(\u_1+s(\u_2-\u_1),\v)-D_{\u}G(\bm 0,\bm 0)\bigr](\u_2-\u_1)\,ds.
\end{align*}
The first term has norm at least $\gamma\|\u_2-\u_1\|$ by \eqref{eq:M0-lower}, and the integral has
norm at most $(\gamma/2)\|\u_2-\u_1\|$ according to \eqref{eq:grad-var}. The triangle inequality therefore
yields
\begin{equation}\label{eq:slice-measure}
\|G(\u_2,\v)-G(\u_1,\v)\|
\geq \frac{\gamma}{2}\|\u_2-\u_1\|.
\end{equation}
Since both samples belong to $S_\epsilon$, 
their outputs are each within
$\epsilon$ of $G(\bm 0,\bm 0)=F_1(\x^\ast)$. Hence, their outputs are at
most $2\epsilon$ apart because
\[\|G(\u_2,\v)-G(\u_1,\v)\| \le \|G(\u_2,\v)-G(\bm 0,\bm 0)\| + \|G(\bm 0,\bm 0)-G(\u_1,\v)\|\le 2\epsilon.\]
So every nonempty slice $A_\v$ satisfies that for every $\u_1,\u_2\in A_\v$, 
\[\frac{\gamma}{2}\|\u_2-\u_1\|\le 2\epsilon, \quad\text{or equivalently}\quad\|\u_2-\u_1\|\le\frac{4\epsilon}{\gamma}.\]
Thus, it has
$q$-dimensional volume at most
\[
\mu_q(A_{\v})
\leq \omega_q\left(\frac{2\epsilon}{\gamma}\right)^q.
\]
The coordinate change in $\v$ preserves such volume estimate for each slice. Hence, for $\|\v\|\leq\rho$, Fubini's theorem gives
\[
\mu_d\!\left(S_\epsilon\cap\mathcal B_\rho(\x^\ast)\right)
=
\int_{\|\v\|\leq\rho}\mu_q(A_{\v})\,d\v
\leq
\omega_r\rho^r\,\omega_q
\left(\frac{2\epsilon}{\gamma}\right)^q.
\]
\end{proof}

\subsection{Proof of the variation bound for the $k$-step second-variation matrix}\label{app:DF}
\begin{proof}[Proof of \Cref{lem:kstep-seconvar}]
Fix $\z=(\x_0,\ldots,\x_{k-1})\in \mathcal{D}_2^k$ and
$\h=(\bm\delta_0,\ldots,\bm\delta_{k-1})\in\Rn^{kd}$.
For $1\leq t\leq k$, denote their first $t$ blocks by
\[
\z_{t-1}:=(\x_0,\ldots,\x_{t-1}),
\qquad
\h_{t-1}:=(\bm\delta_0,\ldots,\bm\delta_{t-1}).
\] 
We can write
\[
\z_t=
\begin{bmatrix}
\z_{t-1}\\ \x_t
\end{bmatrix},
\qquad
\h_t=
\begin{bmatrix}
\h_{t-1}\\ \bm\delta_t
\end{bmatrix}.
\]
The update at time $t$ is given by
\[
F_{t+1}(\z_t)
=
F_t(\z_{t-1})
-\eta g\bigl(F_t(\z_{t-1}),\x_t\bigr).
\]
Differentiating with respect to the two blocks of $\z_t$
gives
\[
DF_{t+1}(\z_t)
=
\begin{bmatrix}
\A_t DF_t(\z_{t-1}) &
-\eta\M(\w_t,\x_t)
\end{bmatrix}.
\]
Consequently,
\begin{align*}
DF_{t+1}(\z_t)\h_t
&=
\begin{bmatrix}
\A_t DF_t(\z_{t-1}) &
-\eta\M(\w_t,\x_t)
\end{bmatrix}
\begin{bmatrix}
\h_{t-1}\\ \bm\delta_t
\end{bmatrix}\\
&=
\A_t DF_t(\z_{t-1})\h_{t-1}
-\eta\M(\w_t,\x_t)\bm\delta_t.
\end{align*}
Iterating this identity yields
\[
DF_t(\z_{t-1})\h_{t-1}
=
-\eta\sum_{j=0}^{t-2}
\A_{t-1}\cdots\A_{j+1}\M(\w_j,\x_j)\bm\delta_j - \eta\M(\w_{t-1},\x_{t-1})\bm\delta_{t-1}.
\]
For every $t\geq1$, the product bound
\eqref{eq:kstep-product-bound} and Cauchy--Schwarz give
\begin{equation}\label{eq:kstep-direction-bound}
\begin{aligned}
\|DF_t(\z_{t-1})\h_{t-1}\|
&\leq \eta B_M
\sum_{j=0}^{t-1}\Pi_{t,j+1}\|\bm\delta_j\|\\
&\leq \eta B_M
\left(\sum_{\ell=0}^{t-1}\Pi_{t,\ell+1}^2\right)^{1/2}
\left(\sum_{j=0}^{t-1}\|\bm\delta_j\|^2\right)^{1/2}.
\end{aligned}
\end{equation}

Now fix a second sequence
$\z'=(\x'_0,\ldots,\x'_{k-1})\in \mathcal{D}_2^k$
and write $\w'_t=F_t(\z'_{t-1})$.
By the fundamental theorem of calculus
and \eqref{eq:kstep-direction-bound} applied in the
direction $\z_{t-1}-\z'_{t-1}$ give
\begin{equation}\label{eq:kstep-state-bound}
\begin{aligned}
\|\w_t-\w'_t\|^2
&\leq
\int_0^1
\left\|
DF_t\bigl(\z'_{t-1}
+\theta(\z_{t-1}-\z'_{t-1})\bigr)
(\z_{t-1}-\z'_{t-1})
\right\|^2\,d\theta\\
&\leq
(\eta B_M)^2
\left(\sum_{\ell=0}^{t-1}\Pi_{t,\ell+1}^2\right)
\sum_{j=0}^{t-1}\|\x_j-\x'_j\|^2.
\end{aligned}
\end{equation}

We next compare the first-order responses along the two
sequences to the same perturbation direction $\h$.
Recall that
\[
\J(\w,\x)
=
D_{(\w,\x)}g(\w,\x)
=
\begin{bmatrix}
\H(\w,\x)&\M(\w,\x)
\end{bmatrix}.
\]
The recursive derivative identity can equivalently be
written as
\[
DF_{t+1}(\z_t)\h_t
=
DF_t(\z_{t-1})\h_{t-1}
-\eta\J(\w_t,\x_t)
\begin{bmatrix}
DF_t(\z_{t-1})\h_{t-1}\\
\bm\delta_t
\end{bmatrix},
\]
and the same identity holds along $\z'$.
Subtracting the gradient contributions in the two updates
and rearranging gives
\[
\begin{aligned}
&\qquad\J(\w_t,\x_t)
\begin{bmatrix}
DF_t(\z_{t-1})\h_{t-1}\\ \bm\delta_t
\end{bmatrix}
-
\J(\w'_t,\x'_t)
\begin{bmatrix}
DF_t(\z'_{t-1})\h_{t-1}\\ \bm\delta_t
\end{bmatrix}\\
&=
\J(\w_t,\x_t)
\begin{bmatrix}
(DF_t(\z_{t-1})-DF_t(\z'_{t-1}))\h_{t-1}\\
\bm 0
\end{bmatrix}+
\bigl(\J(\w_t,\x_t)-\J(\w'_t,\x'_t)\bigr)
\begin{bmatrix}
DF_t(\z'_{t-1})\h_{t-1}\\ \bm\delta_t
\end{bmatrix}\\
&=
\H(\w_t,\x_t)
(DF_t(\z_{t-1})-DF_t(\z'_{t-1}))\h_{t-1}+
\bigl(\J(\w_t,\x_t)-\J(\w'_t,\x'_t)\bigr)
\begin{bmatrix}
DF_t(\z'_{t-1})\h_{t-1}\\ \bm\delta_t
\end{bmatrix}.
\end{aligned}
\]
Substituting this decomposition into the difference of
the two recursive derivative identities yields
\[
\begin{aligned}
(DF_{t+1}(\z_t)-DF_{t+1}(\z'_t))\h_t=
\A_t(DF_t(\z_{t-1})-DF_t(\z'_{t-1}))
\h_{t-1}\\&\hspace{-10em}-
\eta\bigl(\J(\w_t,\x_t)-\J(\w'_t,\x'_t)\bigr)
\begin{bmatrix}
DF_t(\z'_{t-1})\h_{t-1}\\ \bm\delta_t
\end{bmatrix}.
\end{aligned}
\]
Iterating this identity, then taking norms and applying
\eqref{eq:kstep-product-bound}, yields
\[
\|(DF_k(\z)-DF_k(\z'))\h\|
\leq
\eta\sum_{t=0}^{k-1}\Pi_{k,t+1}
\|\J(\w_t,\x_t)-\J(\w'_t,\x'_t)\|
\left\|
\begin{bmatrix}
DF_t(\z'_{t-1})\h_{t-1}\\ \bm\delta_t
\end{bmatrix}
\right\|.
\]
By \textbf{A1} and Cauchy--Schwarz, the right-hand side
is at most
\begin{align*}
\eta L
&\left[
\sum_{t=0}^{k-1}\Pi_{k,t+1}
\bigl(\|\w_t-\w'_t\|^2+\|\x_t-\x'_t\|^2\bigr)
\right]^{1/2}\\
{}\times{}&
\left[
\sum_{t=0}^{k-1}\Pi_{k,t+1}
\bigl(
\|DF_t(\z'_{t-1})\h_{t-1}\|^2
+\|\bm\delta_t\|^2
\bigr)
\right]^{1/2}.
\end{align*}

To bound the second sum, apply
\eqref{eq:kstep-direction-bound} and collect the
coefficient of each $\|\bm\delta_j\|^2$.
Hence
\[
\begin{aligned}
&\sum_{t=0}^{k-1}\Pi_{k,t+1}
\bigl(
\|DF_t(\z'_{t-1})\h_{t-1}\|^2
+\|\bm\delta_t\|^2
\bigr)\\
&\quad\leq
\sum_{j=0}^{k-1}
\left[
\Pi_{k,j+1}
+
(\eta B_M)^2
\sum_{t=j+1}^{k-1}\Pi_{k,t+1}
\sum_{\ell=0}^{t-1}\Pi_{t,\ell+1}^2
\right]\|\bm\delta_j\|^2\\
&\quad\leq
\frac{2C_k}{\eta L}
\sum_{j=0}^{k-1}\|\bm\delta_j\|^2
=
\frac{2C_k}{\eta L}\|\h\|^2.
\end{aligned}
\]
For the first sum, substitute \eqref{eq:kstep-state-bound}
into the term involving $\|\w_t-\w'_t\|^2$ to obtain
\[
\begin{aligned}
&\sum_{t=0}^{k-1}\Pi_{k,t+1}
\bigl(\|\w_t-\w'_t\|^2+\|\x_t-\x'_t\|^2\bigr)\\
&\quad\leq
\sum_{t=0}^{k-1}\Pi_{k,t+1}\|\x_t-\x'_t\|^2+
(\eta B_M)^2
\sum_{t=1}^{k-1}\Pi_{k,t+1}
\left(\sum_{\ell=0}^{t-1}\Pi_{t,\ell+1}^2\right)
\sum_{j=0}^{t-1}\|\x_j-\x'_j\|^2.
\end{aligned}
\]
Switching the order of summation in the second term
from $\sum_{t=1}^{k-1}\sum_{j=0}^{t-1}$ to
$\sum_{j=0}^{k-2}\sum_{t=j+1}^{k-1}$ gives
\[
\begin{aligned}
&\sum_{t=0}^{k-1}\Pi_{k,t+1}
\bigl(\|\w_t-\w'_t\|^2+\|\x_t-\x'_t\|^2\bigr)\\
&\quad\leq
\sum_{j=0}^{k-1}
\left[
\Pi_{k,j+1}
+
(\eta B_M)^2
\sum_{t=j+1}^{k-1}\Pi_{k,t+1}
\sum_{\ell=0}^{t-1}\Pi_{t,\ell+1}^2
\right]\|\x_j-\x'_j\|^2\\
&\quad\leq
\frac{2C_k}{\eta L}
\sum_{j=0}^{k-1}\|\x_j-\x'_j\|^2
=
\frac{2C_k}{\eta L}\|\z-\z'\|^2.
\end{aligned}
\]
Combining the two estimates gives
\[
\|(DF_k(\z)-DF_k(\z'))\h\|
\leq 2C_k\|\z-\z'\|\,\|\h\|.
\]
Taking the supremum over all unit vectors $\h$
proves \eqref{eq:kstep-seconvar-simple}.
\end{proof}

\subsection{Proof of the local volume estimate for $k$-step forging}\label{app:kstep-local}
\begin{proof}[Proof of \Cref{prop:k-local}]
Let $\U\in\Rn^{kd\times q}$ have as its columns $q$ orthonormal right
singular vectors of $\M_k(\z^\ast)$ with singular values at least
$\gamma_k$. Complete these columns to an orthonormal basis of $\Rn^{kd}$
with the columns of $\V\in\Rn^{kd\times r}$. In these coordinates, write
\[
\z=\z^\ast+\U\u+\V\v,
\qquad
G(\u,\v)=F_k(\z^\ast+\U\u+\V\v).
\]
By the chain rule and Lemma~\ref{lem:kstep-seconvar},
\[
D_{\u}G(\bm 0,\bm 0)=DF_k(\z^\ast)\U=-\M_k(\z^\ast)\U.
\]
If $\sigma_1,\ldots,\sigma_q$ are the singular values corresponding to
the columns of $\U$, then for every $\h\in\Rn^q$,
\[
\|D_{\u}G(\bm 0,\bm 0)\h\|^2
=
\|\M_k(\z^\ast)\U\h\|^2
=
\sum_{j=1}^q\sigma_j^2 h_j^2
\geq\gamma_k^2\|\h\|^2.
\]
Moreover, for every $\z\in \mathcal{D}_2^k\cap\mathcal B_\rho(\z^\ast)$,
\[
\begin{aligned}
\|D_{\u}G(\u,\v)-D_{\u}G(\bm 0,\bm 0)\|
&=\|(DF_k(\z)-DF_k(\z^\ast))\U\|\\
&\leq 2C_k\|\z-\z^\ast\|
\leq 2C_k\rho,
\end{aligned}
\]
where we used $\|\U\|=1$.

Fix $\v$ and let $\u_1,\u_2$ be two points on this slice whose data
sequences belong to
$S_\epsilon(\w_0,\z^\ast)\cap\mathcal B_\rho(\z^\ast)$.
 By convexity of $\mathcal{D}_2^k\cap\mathcal B_\rho(\z^\ast)$,
the segment joining the two sequences stays in this set. Integrating
along the segment gives
\[
\begin{aligned}
G(\u_2,\v)-G(\u_1,\v)
={}&D_{\u}G(\bm 0,\bm 0)(\u_2-\u_1)\\
&+\int_0^1
\bigl[D_{\u}G(\u_1+s(\u_2-\u_1),\v)-D_{\u}G(\bm 0,\bm 0)\bigr](\u_2-\u_1)\,ds.
\end{aligned}
\]
The first term has norm at least $\gamma_k\|\u_2-\u_1\|$, and the integral has
norm at most $2C_k\rho\|\u_2-\u_1\|$. Hence
\[
\|G(\u_2,\v)-G(\u_1,\v)\|
\geq(\gamma_k-2C_k\rho)\|\u_2-\u_1\|
\geq\frac{\gamma_k}{2}\|\u_2-\u_1\|.
\]
Since both sequences forge the same target $F_k(\z^\ast)$, the triangle
inequality also gives
\[
\|G(\u_2,\v)-G(\u_1,\v)\|
\leq
\|G(\u_2,\v)-F_k(\z^\ast)\|
+\|G(\u_1,\v)-F_k(\z^\ast)\|
\leq 2\epsilon.
\]
Thus the forging set on each fixed $\v$-slice has diameter at most
$4\epsilon/\gamma_k$, so its
$q$-dimensional volume is at most
$\omega_q(2\epsilon/\gamma_k)^q$.

Finally, the coordinate change is orthogonal, so it preserves volume and
$\|\z-\z^\ast\|^2=\|\u\|^2+\|\v\|^2$. Integrating the slice estimate over
these remaining $r$ coordinates gives the claimed bound.
\end{proof}

\section{Proof of the probability bound}\label{app:probability-proofs}

\label{app:proof-probability}

\begin{proof}[Proof of Theorem~\ref{thm:prob-k}]
Write
\[\widetilde{S}_\epsilon :=\{\z\in\Rn^{kd}:\|\w_k(\z)-\w_k(\z^\ast)\|\le\epsilon\}.\]
Splitting according to whether the sampled sequence lies in $\mathcal{D}_2^k$, we obtain
\[\mathbb P_{\z\sim P^{\otimes k}}(\widetilde{S}_\epsilon)\le
\int_{\widetilde{S}_\epsilon\cap \mathcal{D}_2^k}p_k(\z)\,d\mu_{kd}(\z)
+
\mathbb P_{\z\sim P^{\otimes k}}(\z\notin \mathcal{D}_2^k).\]
We first bound the density on \(\mathcal{D}_2^k\). Since \(p_k\) is continuous and positive, it attains its minimum on this compact set at some \(\widetilde\z\). Moreover,
\[
p_k(\widetilde\z)\operatorname{vol}_{\mathbb R^{kd}}(\mathcal{D}_2^k)
\le
\int_{\mathcal{D}_2^k}p_k(\z)\,d\mu_{kd}(\z)
\le1.
\]
For every \(\z\in \mathcal{D}_2^k\),
\[
\log\frac{p_k(\z)}{p_k(\widetilde\z)}
=\Phi(\widetilde\z)-\Phi(\z)\le\sqrt{k}L_\phi\operatorname{diam}(\mathcal{D}_2^k)=kL_\phi\operatorname{diam}(\mathcal{D}_2),
\]
where the last equality uses
\(\operatorname{diam}(\mathcal{D}_2^k)=\sqrt{k}\operatorname{diam}(\mathcal{D}_2)\).
Consequently,
\[
p_k(\z)
\le
\frac{e^{kL_\phi\operatorname{diam}(\mathcal{D}_2)}}
{\operatorname{vol}_{\mathbb R^{kd}}(\mathcal{D}_2^k)}.
\]
Applying \Cref{thm:k-global} yields
\[
\begin{aligned}
\int_{\widetilde{S}_\epsilon\cap \mathcal{D}_2^k}p_k(\z)\,d\mu_{kd}(\z)
&\le
e^{kL_\phi\operatorname{diam}(\mathcal{D}_2)}
C_{k,\gamma_k}\epsilon^{\vchange{q_k}},\qquad C_{k,\gamma_k}:=\frac{\omega_{r_k}\omega_{q_k}}{\omega_{kd}}
\left(2+\frac{\rho}{\tau}\right)^{kd}
\left(\frac{2}{\gamma_k\rho}\right)^{q_k}
\end{aligned}.
\]

For the contribution outside \(\mathcal{D}_2^k\), the union bound and \textbf{P2} give
\[
\mathbb P_{\z\sim P^{\otimes k}}(\z\notin \mathcal{D}_2^k)\le\sum_{t=0}^{k-1}P(\x_t\notin \mathcal{D}_2)\le kC_{\mathrm{tail}}e^{-d_0^w}.
\]
Combining the two bounds proves the result.
\end{proof}

\rev{\section{An alternative evidence construction}\label{app:alt-evidence}
Recall that for a reference parameter trajectory $\{\w_t^\ast\}_{t=1}^T$ and an alternative one $\{\w_t\}_{t=1}^T$, $\cR_t=\|\w_t-\w_t^\ast\|$ is the observed difference between them at each step. $\nu>1$ and $\lambda>0$ are parameters. $K_t
=
1+\lambda(1-p_t)
h_\nu\left(\frac{\cR_t}{\epsilon_t}\right)$ is the evidence collected at each step with some smooth function $h_\nu$ taking value between $0$ and $1$. The construction below provides an alternative way to define the accumulated evidence with penalties applied cumulatively at small $\cR_t$, under the compact-support setting.}

\rev{Let $u_t$ count the consecutive far points
immediately preceding step $t$, defined recursively by
\[
u_1:=0,\qquad
u_{t+1}:=
\begin{cases}
u_t+1, & \cR_t\ge\nu\epsilon_t,\\
0, & \cR_t<\nu\epsilon_t.
\end{cases}
\]
Consider the modified accumulated evidence
\[
\widetilde M_0:=1,\qquad
\widetilde M_t
:=\widetilde M_{t-1}K_t^{\,1+\log(1+u_t)}.
\]
While the trajectory remains outside the outer tube, $K_t=1$,
so the accumulated evidence remains unchanged. On its first entry
into the outer tube after $m\ge1$ consecutive far points, the
logarithmic evidence increment becomes $\log\widetilde M_t-\log\widetilde M_{t-1}=\bigl(1+\log(1+m)\bigr)\log K_t.$
Thus, the same entry produces a larger increment when preceded
by a longer sequence of far points. In particular, if the trajectory
enters the inner tube $\cR_t\le\epsilon_t$ directly, the multiplier is $\bigl[1+\lambda(1-p_t)\bigr]^{\,1+\log(1+m)}$.
After entry, the counter resets, so subsequent consecutive points
inside the outer tube receive the original exponent one. This
design emphasizes the first return to the tube while preserving
previously accumulated evidence.
Consequently, the same monotonicity and Markov argument as in
\Cref{thm:type1} controls the finite-horizon Type~I error by
$\delta$ whenever $\frac{\lambda}{\delta}
\sum_{t=1}^T(1+\log t)\,p_t(\nu\epsilon_t)
\le\log A$.
Similarly, one can impose additional feasibility condition (\Cref{rem:feasibility}) as needed.}

\section{Proofs for the auditing procedure}\label{app:auditing-proofs}

\subsection{Type I error control}\label{app:proof-type1}

\begin{proof}[Proof of Theorem~\ref{thm:type1}]
Taking logarithms in \eqref{eq:accumulated-evidence} gives
\[
\log M_T
=\sum_{t=1}^T\log\bigl(1+\lambda(1-p_t)h_t\bigr).
\]
Since $0\le h_t\le1$ and $h_t=0$ whenever $\cR_t\ge\nu\epsilon_t$, we have
\[
0\le\log\bigl(1+\lambda(1-p_t)h_t\bigr)
\le
\log\bigl(1+\lambda(1-p_t)\bigr)
\mathbf1_{\{\cR_t<\nu\epsilon_t\}}.
\]
Taking expectations and applying \eqref{eq:audit-probability} at $\epsilon=\nu\epsilon_t$, we obtain
\begin{align*}
\En_{H_0}[\log M_T]
&\le\sum_{t=1}^T
\log\bigl(1+\lambda(1-p_t)\bigr)
\Pn_{H_0}(\cR_t<\nu\epsilon_t)\\
&\le\sum_{t=1}^T
\log\bigl(1+\lambda(1-p_t)\bigr)
\left[C'_{t,\mathcal{D}_2,\gamma_t, \rho_t}(\nu\epsilon_t)^{\vchange{q_t}}
+tC_{\mathrm{tail}}e^{-d_0^w}\right].
\end{align*}
Since $p_t\in[0,1)$,
\[
\log\bigl(1+\lambda(1-p_t)\bigr)
\le\lambda(1-p_t)\le\lambda.
\]
Consequently,
\[
\En_{H_0}[\log M_T]
\le\lambda\sum_{t=1}^T
\left[C'_{t,\mathcal{D}_2,\gamma_t, \rho_t}(\nu\epsilon_t)^{\vchange{q_t}}
+tC_{\mathrm{tail}}e^{-d_0^w}\right].
\]
By \eqref{eq:crossing-terminal}, and since $\log M_T\ge0$, Markov's inequality gives
\[
\Pn_{H_0}(\tau_A\le T)
=\Pn_{H_0}(\log M_T\ge\log A)
\le\frac{\En_{H_0}[\log M_T]}{\log A}.
\]
Combining these inequalities with \eqref{eq:type1-condition} then yields the stated error control.
\end{proof}

\subsection{Tolerance decay rates}\label{app:proof-tolerance}
Corollary~\ref{cor:eps-decay-rate-A3} and Corollary~\ref{cor:eps-decay-rate} follow from the same stream of calculation. In the proof below, we first find the expression for $-\log(\nu\epsilon_t^\ast)$ and then substitute the relation $td-r_t = q>0$ for Corollary~\ref{cor:eps-decay-rate-A3} and $\textcolor{blue}{td-r_t\ge\beta td}$ for Corollary~\ref{cor:eps-decay-rate}.
\begin{proof}[Proof of Corollary~\ref{cor:eps-decay-rate-A3} and Corollary~\ref{cor:eps-decay-rate}] 
    Taking logarithms of \eqref{eq:cond-rate} and using $td-r_t>0$ yields
\[
\log\epsilon_t
\le-\log\nu
-\textcolor{blue}{\frac{1}{q_t}}\log C'_{t,\mathcal{D}_2,\gamma_t, \rho_t}
+\textcolor{blue}{\frac{1}{q_t}}
\log\!\left(\frac{\delta\log A}{\lambda}\right).
\]
This gives a necessary upper bound on each tolerance for
satisfying \eqref{eq:A-lower}.
Let $\epsilon_t^\ast$ be the upper bound on the tolerance at step $t$. 
Therefore,
\begin{equation}\label{eq:margin-log-rate}
\log\epsilon_t^\ast
=-\log\nu-\textcolor{blue}{\frac{1}{q_t}}\log C'_{t,\mathcal{D}_2,\gamma_t, \rho_t}
+{\frac{1}{q_t}}
\log\!\left(\frac{\delta\log A}{\lambda}\right).
\end{equation}
In the remaining analysis, we expand $\log C'_{t,\mathcal{D}_2,\gamma_t, \rho_t}$ and estimate $\epsilon_t^\ast$ for general cases with $\alpha>1$ and for convexity separately. Recall that
\[
C'_{t,\mathcal{D}_2,\gamma_t, \rho_t}
=
e^{tL_\phi\operatorname{diam}(\mathcal{D}_2)}
\textcolor{blue}{\frac{\omega_{r_t}\omega_{q_t}}{\omega_{td}}
\left(2+\frac{\rho_t}{\tau}\right)^{td}
\left(\frac{2}{\gamma_t\rho_t}\right)^{q_t},}\qquad \omega_{td}:=\frac{\pi^{td/2}}{\Gamma(td/2+1)}.
\]
Write
\begingroup
\begin{align*}
\log C'_{t,\mathcal{D}_2,\gamma_t, \rho_t}
={}&tL_\phi\operatorname{diam}(\mathcal{D}_2)
+\log\frac{\omega_{r_t}\omega_{q_t}}{\omega_{td}}\\
&+td\log\!\left(2+\frac{\rho_t}{\tau}\right)
+q_t\log\frac{8C_t}{\gamma_t^2},
\qquad \rho_t=\frac{\gamma_t}{4C_t}.
\end{align*}
The powers of $\pi$ in the volume ratio cancel. Put $a=q_t/2$ and
$b=r_t/2$, so that
\[
\frac{\omega_{r_t}\omega_{q_t}}{\omega_{td}}
=\frac{\Gamma(1+a+b)}{\Gamma(1+a)\Gamma(1+b)}.
\]
If $r_t=0$, then $q_t=td$ and the volume ratio equals one. Stirling's formula in the uniform form
\[
\log\Gamma(1+x)
=x\log x-x+\tfrac12\log(1+x)+s(x),\qquad x\ge0,
\]
\rev{with $s(x)\in[0,\frac12\log(2\pi)]$}
gives
\begin{align*}
\log\frac{\omega_{r_t}\omega_{q_t}}{\omega_{td}}
={}&a\log\frac{a+b}{a}
+b\log\!\left(1+\frac{a}{b}\right)\\
&+\frac12\log\frac{1+a+b}{(1+a)(1+b)}+\rev{s(a+b)-s(a)-s(b)}.
\end{align*}
The second term belongs to $[0,a]$. The third term belongs to
$[-\tfrac12\log(1+a),0]$, and \rev{$s(a+b)-s(a)-s(b)\in[-\log(2\pi),\frac12\log(2\pi)]$}. Since $q_t=2a\ge1$, division by $q_t$ yields
\begin{equation}\label{eq:coefficient-stirling}
\frac1{q_t}\log\frac{\omega_{r_t}\omega_{q_t}}{\omega_{td}}
=\frac12\log\frac{td}{q_t}+\rev{c_t},
\qquad 1\le q_t\le td,
\end{equation}
\rev{for some uniformly bounded $c_t$. Moreover, using $0\le\log(1+x)\le x$ for $x\ge 0$, we have
\[0\le td\log\left(2+\frac{\rho_t}{\tau}\right)-td\log 2\le\frac{td\rho_t}{2\tau}.\]
Since $\gamma_t=\gamma t^{-v}\le\gamma$ for $t\ge1$ and $v\ge0$, the lower bounds
$C_t\ge\underline c\,\alpha^{2t}$ in the general case and
$C_t\ge\underline c'\,t^2$ under convexity give
\[
\rho_t=\frac{\gamma_t}{4C_t}\le\frac{\gamma}{4\underline c}\,\alpha^{-2t}
\quad\text{and}\quad
\rho_t\le\frac{\gamma}{4\underline c'}\,t^{-2},
\]
respectively for some constants $\underline c$, $\underline c'$. Since $\alpha>1$, the function $t\mapsto t\alpha^{-2t}$ is bounded on
$t\ge1$, with maximum at most $(2e\log\alpha)^{-1}$. Also $t^{-1}\le1$ for $t\ge1$.
Hence $t\rho_t$ is bounded by a constant not depending on $t$, in both cases.
Therefore, there exists some uniformly bounded $\widetilde{c_t}$ such that 
\begin{align}\label{eq:coefficient-leading}
\log C'_{t,\mathcal{D}_2,\gamma_t, \rho_t}
={}&t\bigl[L_\phi\operatorname{diam}(\mathcal{D}_2)+d\log2\bigr]
+q_t\log\frac{8C_t}{\gamma_t^2}\nonumber\\
&+\log\frac{\omega_{r_t}\omega_{q_t}}{\omega_{td}}+\widetilde{c_t}.
\end{align}.}

\endgroup
In particular, we distinguish two cases with the choice of $C_t$ given in \Cref{rem:alpha}.

\paragraph{General case with $\alpha>1.$}
From \Cref{rem:alpha}, \textcolor{blue}{taking $\Pi_{i,j}=\alpha^{i-j}$ in \eqref{eq:Ck-def} makes the maximum occur at $j=0$. Summing the geometric series gives}
\[
C_t=\frac{\eta L}{2}\left[
\alpha^{t-1}+(\eta B_M)^2
\frac{(\alpha^t-1)(\alpha^{t-1}-1)}{(\alpha-1)(\alpha^2-1)}
\right],\qquad \text{where} \quad\alpha=1+\eta B_H>1.
\]
Let 
\[
C_0:=\frac{\eta L}{2}
\frac{(\eta B_M)^2}{\alpha(\alpha-1)(\alpha^2-1)}.
\]
\rev{Then $\alpha^{-2t}C_t = \frac{\eta L}{2}\alpha^{-t-1}+C_0(1-\alpha^{-t})(1-\alpha^{1-t})$ and hence $C_t\asymp\alpha^{2t}$ for all $t\ge1$.}
 Since $\gamma_t=\gamma t^{-v}$,
\[
\log\gamma_t=\log\gamma-v\log t.
\]
\rev{Therefore, there exists some uniformly bounded $\widetilde{\widetilde{c_t}}$ such that
\[\log\frac{8C_t}{\gamma_t^2} = 2t\log\alpha+2v\log t + \widetilde{\widetilde{c_t}}.\]}
Substituting into \eqref{eq:coefficient-leading} yields
\begingroup
\begin{align}\label{eq:logC-general}
\log C'_{t,\mathcal{D}_2,\gamma_t, \rho_t}
={}&q_t\bigl(2t\log\alpha+2v\log t\bigr)
+t\bigl[L_\phi\operatorname{diam}(\mathcal{D}_2)+d\log2\bigr]\nonumber\\
&+\log\frac{\omega_{r_t}\omega_{q_t}}{\omega_{td}}+q_t \widetilde{\widetilde{c_t}} + \widetilde{c_t}.
\end{align}
\endgroup
\paragraph{Under convexity.}
If $f(\cdot,\x)$ is convex on $\mathcal{D}_1$ for every $\x\in \mathcal{D}_2$
and $\eta B_H\le2$, according to \Cref{rem:alpha} \textcolor{blue}{we may take $\Pi_{i,j}=1$ in \eqref{eq:Ck-def}. The maximum is again attained at $j=0$, and}
\[
C_t=\frac{\eta L}{2}
\left[1+\frac{(\eta B_M)^2t(t-1)}2\right].
\]
In this case, let
\[
C_0:=\frac{\eta L(\eta B_M)^2}{4}>0.
\]
Then
\[
C_t=C_0t^2-C_0t+\frac{\eta L}{2},
\]
\rev{so $t^{-2}C_t = \frac{\eta L}{2t^2} + C_0(1-\frac1t)>0$ for every $t\ge1$. Hence $C_t\asymp t^2$.} 
Similarly we obtain
\rev{\[\log\frac{8C_t}{\gamma_t^2} = (2+2v)\log t + \widetilde{\widetilde{c_t}}'\] for some uniformly bounded $\widetilde{\widetilde{c_t}}'$.}

Consequently,
\begingroup
\begin{align}\label{eq:logC-convex}
\log C'_{t,\mathcal{D}_2,\gamma_t, \rho_t}
={}&q_t(2+2v)\log t
+t\bigl[L_\phi\operatorname{diam}(\mathcal{D}_2)+d\log2\bigr]\nonumber\\
&+\log\frac{\omega_{r_t}\omega_{q_t}}{\omega_{td}}+q_t\widetilde{\widetilde{c_t}}' + \widetilde{c_t}.
\end{align}
\endgroup

Recall that the condition (\eqref{eq:margin-log-rate}) has the exact identity
\begin{equation}\label{eq:negative-log-tolerance}
-\log(\nu\epsilon_t^\ast)
=
\frac{
\textcolor{blue}{\log C'_{t,\mathcal{D}_2,\gamma_t, \rho_t}-\log(\delta\log A/\lambda)}}{\textcolor{blue}{q_t}}.
\end{equation}
The second term in the numerator is constant. 
Substituting the preceding two expansions, \eqref{eq:logC-general} for general cases and \eqref{eq:logC-convex} under convexity, with \eqref{eq:coefficient-stirling} gives the formulas for the $\epsilon^\ast_t$
    \[
    -\log(\nu\epsilon_t^\ast)
    =
    \textcolor{blue}{\begin{aligned}[t]
&2t\log\alpha+2v\log t
+\frac{t}{q_t}\bigl[L_\phi\operatorname{diam}(\mathcal{D}_2)+d\log2\bigr]\\
&\qquad+\frac12\log\frac{td}{q_t}+c^{(1)}_t,
\end{aligned}}
    \] \rev{for some uniformly bounded $c^{(1)}_t$.}
    If $f(\cdot,\x)$ is convex on $\mathcal{D}_1$ for every
    $\x\in \mathcal{D}_2$, and $\eta B_H\le2$,
    then
    \[
    -\log(\nu\epsilon_t^\ast)
    =
    \textcolor{blue}{\begin{aligned}[t]
&(2+2v)\log t
+\frac{t}{q_t}\bigl[L_\phi\operatorname{diam}(\mathcal{D}_2)+d\log2\bigr]\\
&\qquad+\frac12\log\frac{td}{q_t}+c^{(2)}_t,
\end{aligned}}
    \] \rev{for some uniformly bounded $c^{(2)}_t$.}
Suppose that $td-r_t=q$ for some fixed integer $q\ge1$. \textcolor{blue}{Then $\tfrac12\log(td/q)=\tfrac12\log t+\mathcal O(1)$.}
Substituting $td-r_t=q$ into the preceding expansions and
exponentiating gives, in the general case with $\alpha>1$,
\[
\epsilon_t^\ast
\asymp\exp\!\left[
\textcolor{blue}{-\left(2\log\alpha+
\frac{L_\phi\operatorname{diam}(\mathcal{D}_2)+d\log2}{q}\right)t
-\left(2v+\frac12\right)\log t}
\right].
\]If $f(\cdot,\x)$ is convex on $\mathcal{D}_1$ for every
$\x\in \mathcal{D}_2$ and $\eta B_H\le2$, the same substitution gives
\[
\epsilon_t^\ast
\asymp\exp\!\left[
\textcolor{blue}{-\frac{L_\phi\operatorname{diam}(\mathcal{D}_2)+d\log2}{q}\,t
-\left(2v+\frac52\right)\log t}
\right].
\]
Thus, for a fixed number of retained directions, the tolerance upper
bound decays \textcolor{blue}{exponentially} in both cases. This proves \Cref{cor:eps-decay-rate-A3}.

Now suppose $(td-r_t)/(td)=b_t\ge\beta$.
\textcolor{blue}{Since $t/q_t=1/(db_t)\le1/(d\beta)$ and $0\le\log(td/q_t)=\log(1/b_t)\le\log(1/\beta)$, the terms involving $t/q_t$ and $\log(td/q_t)$
in both expansions are uniformly bounded in $t$. In the general case, this gives $\epsilon_t^\ast
\asymp\textcolor{blue}{\alpha^{-2t}\,t^{-2v}}$.}
Similarly, under convexity we have \rev{$\epsilon_t^\ast\asymp t^{-(2+2v)}$.}


\end{proof}

\section{Proofs of the spectral results}\label{app:spectral-proofs}

\subsection{Restriction on the spectral threshold}\label{app:proof-gamma}
\begin{proof}[Proof of Proposition~\ref{prop:positive-fraction-threshold}]
Recall that 
\[
\M_t=
\bigl[
\eta\A_{t-1}\cdots\A_1\M(\w_0,\x_0),
\ldots,
\eta\A_{t-1}\M(\w_{t-2},\x_{t-2}),
\eta\M(\w_{t-1},\x_{t-1})
\bigr].
\]
Define $\C_{t,s}:=\eta\A_{t-1}\cdots\A_{s+1}\M(\w_s,\x_s)$ for $0\le s\le t-2$, and $\C_{t,s}:=\eta\M(\w_{t-1},\x_{t-1})$ for $s = t-1$. Then,
$\M_t=[\C_{t,0},\ldots,\C_{t,t-1}]$.
 By submultiplicativity of the operator norm and the bound in \textbf{A2},
\[
\|\C_{t,s}\|\le\eta a^{t-1-s}B_M.
\]
Let $\|\cdot\|_F$ denote the Frobenius norm. Since $\C_{t,s}$ has $d$ columns, with $\bm e_i$ the standard coordinate vectors,
\[
\|\C_{t,s}\|_F^2=\sum_{i=1}^d\|\C_{t,s}\bm e_i\|^2
\le d\|\C_{t,s}\|^2
\le\eta^2d a^{2(t-1-s)}B_M^2.
\]
The squared Frobenius norm of a concatenated matrix is the sum of those of its blocks. Hence
\begin{align*}
\|\M_t\|_F^2
&=\sum_{s=0}^{t-1}\|\C_{t,s}\|_F^2
\le\eta^2dB_M^2\sum_{s=0}^{t-1}a^{2(t-1-s)}=\eta^2dB_M^2\frac{1-a^{2t}}{1-a^2}.
\end{align*}
If at least $\beta td$ singular values exceed or equal $\gamma_t$, their squared sum is at least $\beta td\gamma_t^2$.
More explicitly, $td-r_t\ge\beta td$ give
\[
\beta td\gamma_t^2\le(td-r_t)\gamma_t^2
\le\sum_j\sigma_j(\M_t)^2
=\|\M_t\|_F^2
\le\eta^2dB_M^2\frac{1-a^{2t}}{1-a^2}.
\]
Dividing by $\beta td$ and taking square roots proves 
\[
\gamma_t\le\eta B_M\sqrt{\frac{1-a^{2t}}{\beta t(1-a^2)}}
\le\frac{\eta B_M}{\sqrt{\beta(1-a^2)t}}.
\]
where the second inequality follows from $1-a^{2t}\le1$.
\end{proof}

\subsection{Preservation of strong directions under loss functions affine in data}\label{app:proof-bil}

\begin{proof}[Proof of \Cref{prop:bilinear-spectrum}]
Differentiating in $\w$ and then in $\x$ gives
\[
\nabla_{\w}f(\w,\x)=\nabla h(\w)+\B\x,
\qquad D_{\x}\nabla_{\w}f(\w,\x)=\B.
\]
Here $\M(\w,\x)=\B$, so the newest block gives $\M_t\M_t^\top\succeq\eta^2\B\B^\top$.
Writing eigenvalues in nonincreasing order, the Courant--Fischer comparison yields
\[
\sigma_q(\M_t)^2
=\lambda_q(\M_t\M_t^\top)
\ge\eta^2\lambda_q(\B\B^\top)
=\eta^2\sigma_q(\B)^2.
\]
Since $\rank\B=q$, we have $\sigma_q(\B)>0$. Taking square roots shows that at least $q$ singular values are at least $\eta\sigma_q(\B)$, uniformly over trajectories, as required by \textbf{A3} with $r_t=td-q$.
\end{proof}
\subsection{Preservation of strong directions under kernel losses}\label{app:kernel}
We first present a lemma that estimates the lower bound for the singular values of a \(2\times2\) triangular block matrix.
\begin{lem}
    \label{lem:orthogonal-reduction}
Let $p\ge 1$, $a,b\in\mathbb R$, and $\bm{v}\in\mathbb R^p$.
Define
\[
\bm{M}:=
\begin{pmatrix}
a\bm{I}_p&\bm 0\\
\bm{v}^{\top}&b
\end{pmatrix},
\qquad
\bm{C}:=
\begin{pmatrix}
a&0\\
\|\bm{v}\|&b
\end{pmatrix}.
\]
There exists an orthogonal matrix
$\bm{T}\in\mathbb R^{(p+1)\times(p+1)}$ such that
\[
\bm{T}^{\top}\bm{M}\bm{T}
=
\begin{pmatrix}
\bm{C}&\bm 0\\
\bm 0&a\bm{I}_{p-1}
\end{pmatrix},
\]
where the second block is absent if $p=1$.
Consequently, the singular values of $\bm{M}$, counted with
multiplicity, consist of the two singular values of $\bm{C}$
and $|a|$ with multiplicity $p-1$. Moreover, $\sigma_{\min}(\bm{M})=\sigma_{\min}(\bm{C})$.
\end{lem}

\begin{proof}
If $\bm{v}\ne 0$, choose an orthogonal matrix
$\bm{Q}\in\mathbb R^{p\times p}$ whose first column is
$\bm{v}/\|\bm{v}\|$, completing this vector to an orthonormal
basis of $\mathbb R^p$. The remaining columns are perpendicular
to $\bm{v}$, and hence
\[
\bm{Q}^{\top}\bm{v}=\|\bm{v}\|\bm{e}_1,
\]
where $\bm{e}_1$ is the first standard basis vector of
$\mathbb R^p$. If $\bm{v}=0$, the same identity holds with
$\bm{Q}=\bm{I}_p$.

Set $\bm{D}:=\operatorname{diag}(\bm{Q},1)$.
Since $\bm{Q}^{\top}\bm{Q}=\bm{I}_p$, direct multiplication gives
\[
\bm{D}^{\top}\bm{M}\bm{D}
=
\begin{pmatrix}
a\bm{I}_p&\bm 0\\
\bm{v}^{\top}\bm{Q}&b
\end{pmatrix}
=
\begin{pmatrix}
a\bm{I}_p&\bm 0\\
\|\bm{v}\|\bm{e}_1^{\top}&b
\end{pmatrix}.
\]
For $p\ge 2$, let
\[
\bm{P}:=
\begin{pmatrix}
\bm{e}_1&\bm{e}_{p+1}&\bm{e}_2&\cdots&\bm{e}_p
\end{pmatrix},
\]
where these standard basis vectors belong to $\mathbb R^{p+1}$.
Right multiplication by $\bm{P}$ reorders the columns in the
order $1,p+1,2,\ldots,p$, and left multiplication by
$\bm{P}^{\top}$ reorders the rows in the same order. Therefore,
\[
\bm{P}^{\top}\bm{D}^{\top}\bm{M}\bm{D}\bm{P}
=
\begin{pmatrix}
a&0&\bm 0\\
\|\bm{v}\|&b&\bm 0\\
\bm 0&\bm 0&a\bm{I}_{p-1}
\end{pmatrix}
=
\begin{pmatrix}
\bm{C}&\bm 0\\
\bm 0&a\bm{I}_{p-1}
\end{pmatrix}.
\]
When $p=1$, take $\bm{P}=\bm{I}_2$; in this case,
$\bm{D}^{\top}\bm{M}\bm{D}=\bm{C}$.
In either case, $\bm{T}:=\bm{D}\bm{P}$ is orthogonal and gives
the asserted reduction.

To verify preservation of singular values, observe that
\[
\bigl(\bm{T}^{\top}\bm{M}\bm{T}\bigr)^{\top}
\bigl(\bm{T}^{\top}\bm{M}\bm{T}\bigr)
=
\bm{T}^{\top}\bm{M}^{\top}\bm{M}\bm{T}.
\]
The right-hand side is similar to $\bm{M}^{\top}\bm{M}$,
so the two matrices have the same eigenvalues.
Taking their nonnegative square roots shows that
$\bm{T}^{\top}\bm{M}\bm{T}$ and $\bm{M}$ have the same
singular values. The stated list of singular values follows
from the block-diagonal form.

Finally, $\bm{C}$ and $\bm{C}^{\top}$ have the same singular
values, and 
\[
\sigma_{\min}(\bm{C})
=
\min_{\substack{\bm{z}\in\mathbb R^2\\ \|\bm{z}\|=1}}
\|\bm{C}^{\top}\bm{z}\|
\le
\|\bm{C}^{\top}\bm{e}_1\|
=
|a|.
\]
Hence, for $p\ge 2$,
\[
\sigma_{\min}(\bm{M})
=
\min\bigl\{\sigma_{\min}(\bm{C}),|a|\bigr\}
=
\sigma_{\min}(\bm{C}).
\]
For $p=1$, the same conclusion follows directly from
$\bm{T}^{\top}\bm{M}\bm{T}=\bm{C}$.
\end{proof}

We now present the complete proof for the proposition regarding the singular value analysis for the second variation matrix of a kernel loss.
\begin{proof}[Proof of Proposition~\ref{prop:kernel-spectrum}]
    Recall that 
    \[f_y(\w,\x)=\ell(\w^\top\psi(\x),y)+\frac{\lambda}{2}\|\w\|^2,
\qquad
\|\psi(\x)\|=1,\quad D\psi(\x)^\top D\psi(\x)\succeq\mu^2 \I_p.\]
Differentiating $\psi(\x)^\top\psi(\x)=1$ gives $\psi(\x)^\top D\psi(\x)=0$. Write $s:=\w^\top\psi(\x)$. The parameter gradient is
\[
g_y(\w,\x):=\nabla_{\w}f_y(\w,\x)
=\partial_s\ell(s,y)\psi(\x)+\lambda\w.
\]
For \textup{(i)}, write the mixed derivatives with respect to $\x$ as $\M_\x := D_{\x}g_y(\w,\x)$. Holding $y$ fixed and differentiating in an input direction $\h\in\mathbb R^p$ gives
\[
\M_{\x}\h=D_{\x}g_y(\w,\x)\h
=\partial_s\ell(s,y)D\psi(\x)\h+\partial_s^2\ell(s,y)\psi(\x)\w^\top D\psi(\x)\h.
\]
The two terms are perpendicular because $\psi(\x)^\top D\psi(\x)\h=0$. Using $\|\psi(\x)\|=1$, $|\partial_s\ell|\ge c$, and $D\psi(\x)^\top D\psi(\x)\succeq\mu^2\I_p$, we obtain
\begin{align*}
\|\M_{\x}\h\|^2
&=|\partial_s\ell(s,y)|^2\|D\psi(\x)\h\|^2
+|\partial_s^2\ell(s,y)|^2|\w^\top D\psi(\x)\h|^2\\
&\ge c^2\|D\psi(\x)\h\|^2
\ge c^2\mu^2\|\h\|^2.
\end{align*}
Taking the infimum over unit $\h$ proves $\sigma_p(\M_{\x})\ge c\mu$. Proposition~\ref{prop:spectral-update} gives $\sigma_p(\M_{\x,t})\ge\eta c\mu$ for every $t\ge1$.

For \textup{(ii)}, now $g_y(\w,\x)=(s-y)\psi(\x)+\lambda\w$, so differentiation in $\x$ and $y$ gives
\[
\M_{(\x,y)}
=\left[\,(s-y)D\psi(\x)+\psi(\x)\w^\top D\psi(\x)\mid-\psi(\x)\,\right].
\]
Let $\G=D\psi(\x)^\top D\psi(\x)\succeq\mu^2\I_p$ and $\U=D\psi(\x)\G^{-1/2}$. Then
$\U^\top \U=\I_p$, $\U^\top\psi=0$, and $D\psi(\x)=\U\G^{1/2}$. Then we can write\[\M_{(\x,y)} = \left[(s-y)\U\G^{1/2}+\psi(\w^\top \U)\G^{1/2}\mid-\psi\right] = \begin{pmatrix}\U&\psi\end{pmatrix}\begin{pmatrix}(s-y)\I_p&\bm 0\\(\U^\top\w)^\top&-1\end{pmatrix}\begin{pmatrix}\G^{1/2}&\bm 0\\\bm 0&1\end{pmatrix}.\]
In particular, we have $\begin{pmatrix}\U&\psi\end{pmatrix}$ being orthonormal and $\|\U^\top\w\|\le\allowbreak\|\w\|\le\allowbreak R$.
Let
\[
\S:=\begin{pmatrix}(s-y)\I_p&0\\(\U^\top\w)^\top&-1\end{pmatrix}.
\]
Next, we lower bound the singular values of $\S$. According to \Cref{lem:orthogonal-reduction}, singular values of $\S$ are the same as those of 
\[ \begin{pmatrix}\C&\bm 0\\\bm 0&(s-y)\I_{p-1}\end{pmatrix},\qquad\text{where}\qquad\C=\begin{pmatrix}s-y&0\\\|\U^\top\w\|&-1\end{pmatrix}.\] 
The product of the two singular values of $\C$ is $|\det \C|=|s-y|$, while its largest singular value is at most $\|\C\|_F$. Therefore,
\[
\sigma_{\min}(\C)
=\frac{|s-y|}{\sigma_{\max}(\C)}
\ge\frac{|s-y|}{\sqrt{(s-y)^2+1+\|\U^\top\w\|^2}}
\ge\frac{|s-y|}{\sqrt{(s-y)^2+1+R^2}}.
\]
Since $x/\sqrt{x^2+1+R^2}$ is increasing for $x\ge0$, the residual assumption $|s-y|\ge\delta>0$ gives
\[
\sigma_{\min}(\S)
\ge\frac{|s-y|}{\sqrt{(s-y)^2+1+R^2}}
\ge\frac{\delta}{\sqrt{\delta^2+1+R^2}}.
\]
Finally, $\begin{pmatrix}\U&\psi\end{pmatrix}$ preserves norms and $\G^{1/2}\succeq\mu \I_p$. For every $\z\in\mathbb R^{p+1}$,
\begin{align*}
\|\M_{(\x,y)}\z\|
&=\|\S\operatorname{diag}(\G^{1/2},1)\z\|\\
&\ge\frac{\delta}{\sqrt{\delta^2+1+R^2}}
\|\operatorname{diag}(\G^{1/2},1)\z\|\\
&\ge\min\{\mu,1\}\frac{\delta}{\sqrt{\delta^2+1+R^2}}\|\z\|.
\end{align*}
Taking the infimum over unit $\z$ and applying Proposition~\ref{prop:spectral-update} proves the asserted lower bound for $\sigma_{p+1}(\M_t)$. In both cases, at least $q$ singular values exceed or equal the stated $\gamma_t$, so $r_t=td-q$ satisfies \textbf{A3}.
\end{proof}

\subsection{Ridge-regularized kernel logistic regression}\label{app:rigde}
\begin{proof}[Proof of \Cref{cor:ridge}]
Write $s = \w^\top\psi(\x)$. For $\ell(s,y)=\log(1+e^{-ys})$, direct differentiation gives
\[
\partial_s\ell(s,y)
=
-\frac{y}{1+e^{ys}},
\qquad
\partial_s^2\ell(s,y)
=
\frac{e^{ys}}{(1+e^{ys})^2}.
\]
Thus $|\partial_s\ell(0,y)|=1/2$ and
$0\le\partial_s^2\ell(s,y)\le1/4$ for every $s\in\mathbb R$.
Direct calculation gives
\[
\nabla_{\w}f_y(\w,\x)
=
\partial_s\ell(s,y)\psi+\lambda\w,
\qquad
\H_y(\w,\x)
:=
\nabla_{\w}^2f_y(\w,\x)
=
\partial_s^2\ell(s,y)\psi\psi^\top+\lambda\bm I.
\]
Since $\|\psi\|=1$,
\[
\lambda\bm I
\preceq \H_y(\w,\x)
\preceq(\lambda+1/4)\bm I 
\]
uniformly in $\w$ and $\x$.

For each admissible input $\x$, define the update map $F_{\x}(\w):=\w-\eta\nabla_{\w}f_y(\w,\x)$.
The stepsize condition implies
\[
0\preceq D_\w F_{\x}(\w)
=
\bm I-\eta \H_y(\w,\x)
\preceq(1-\eta\lambda)\bm I.
\]
Therefore, by the integral mean-value formula,
\[
\|F_{\x}(\w)-F_{\x}(\bm 0)\|
=
\left\|
\int_0^1 D_\w F_{\x}(\theta\w)\w\,d\theta
\right\|
\le(1-\eta\lambda)\|\w\|.
\]
Moreover,
\[
F_{\x}(\bm 0)=\frac{\eta y}{2}\psi(\x),
\qquad
\|F_{\x}(\bm 0)\|=\frac{\eta}{2}.
\]
It follows that, for every admissible input sequence,
\[
\|\w_{t+1}\|
=
\|F_{\x_t}(\w_t)\|
\le(1-\eta\lambda)\|\w_t\|+\frac{\eta}{2}.
\]
Starting from $\w_0=\bm 0$, induction yields
\[
\|\w_t\|
\le
\frac{\eta}{2}\sum_{j=0}^{t-1}(1-\eta\lambda)^j
=
\frac{1-(1-\eta\lambda)^t}{2\lambda}
\le\frac{1}{2\lambda}.
\]

Thus, $|s|\le\|\w\|\|\psi(\x)\|\le R$, and 
\[
|\partial_s\ell(s,y)|
=
\frac{1}{1+e^{ys}}
\ge
\frac{1}{1+e^R}.
\]
Applying Proposition~\ref{prop:kernel-spectrum} \textup{(i)}
with $c=(1+e^R)^{-1}$ proves the claimed choices of
$q$, $r_t$, and $\gamma_t$.
\end{proof}
\end{appendices}
\bibliographystyle{plainnat}
\bibliography{ext1_reference}
\end{document}